\RequirePackage{fix-cm}
\documentclass{article}
\usepackage{iclr2027_conference,times}

\usepackage{amsmath,amsfonts,bm}

\def\eqref#1{equation~\ref{#1}}

\def\1{\bm{1}}

\DeclareMathAlphabet{\mathsfit}{\encodingdefault}{\sfdefault}{m}{sl}
\SetMathAlphabet{\mathsfit}{bold}{\encodingdefault}{\sfdefault}{bx}{n}

\def\gD{{\mathcal{D}}}

\def\gL{{\mathcal{L}}}

\def\gT{{\mathcal{T}}}

\usepackage[normalem]{ulem}\usepackage{algpseudocode}
\usepackage{algorithm}
\usepackage{hyperref}
\usepackage{url}
\usepackage{subcaption}
\usepackage{graphicx}
\usepackage{booktabs}
\usepackage{xcolor}
\usepackage{multirow}
\usepackage{enumitem}

\usepackage{verbatim}

\usepackage{amsthm}

\theoremstyle{plain}
\newtheorem{theorem}{Theorem}[section]

\theoremstyle{definition}

\theoremstyle{remark}

\usepackage{xcolor}
\usepackage{booktabs}

\usepackage{tabularx,booktabs}

\iclrfinalcopy

\makeatletter
\renewcommand{\eqref}[1]{\textup{\tagform@{\ref{#1}}}}
\makeatother
\title{
ActivationSMC: Sequential Monte Carlo for Optimizing Activation Steering
}

\author{Yuhao Huang$^1$, Drake Brown$^1$, Xin Tong$^2$, Bao Wang$^1$ \thanks{Yuhao Huang and Drake Brown are co-first authors.\\ \hspace{1cm} Correspond to \texttt{wangbaonj@gmail.com} or \texttt{xin.t.tong@nus.edu.sg}} \\
$^1$Department of Mathematics and Scientific Computing and Imaging (SCI) Institute \\
University of Utah, Salt Lake City, UT, 84102, USA\\
$^2$Department of Mathematics, National University of Singapore, Singapore 119076\\
}

\begin{document}

\maketitle
\lhead{Preprint}

\begin{abstract}

Activation steering controls pretrained language models and beyond at inference by modifying internal activations, but its effectiveness hinges on jointly deciding where and how strongly to intervene. This creates a hard optimization over a mixed discrete-continuous space with coupled layer choices and often non-differentiable rewards, poorly handled by fixed grids or greedy decoupled search. We introduce {\bf ActivationSMC}, a derivative-free black-box framework based on Sequential Monte Carlo that maintains a population of full steering configurations. It guides the population toward high-reward regions via reweighting, resampling, and stochastic mutation that preserves diverse
{configurations}, with a multi-fidelity schedule that uses small subsets for cheap early exploration and larger subsets for precise refinement. Without updating model weights, ActivationSMC configures off-the-shelf activation steering operators such as COLD-Steer, AUSteer, CAA, and Spherical Steering. Across TruthfulQA, R-Bench, AMBER, as well as text-to-image generation using Stable Diffusion, ActivationSMC consistently outperforms native tuning. It improves collapsed baselines by up to 28.9\%, raises compositional text-to-image alignment by 20–30\% across four steering operators, and substantially widens its lead as joint multi-layer optimization exposes the breakdown of decoupled heuristics.

\end{abstract}

\vspace{-0.35cm}
\section{Introduction}
\vspace{-0.2cm}

Activation steering is an inference-time substrate for controlling pretrained transformers and beyond. By modifying activations during the forward pass, it enables post-training alignment, safety, and style adaptation without weight updates. The paradigm has progressed rapidly from adding contrastive vectors to the residual stream \citep{turner2023steering,rimsky2024steering,zou2023representation} to learned, sparse, or geometric transformations of internal states \citep{wu2024reft,sharma2026cold,feng2026fine,vu2025angular,you2026spherical}. Parallel work has refined \textit{where} to intervene via precise localization across layers, heads, and units \citep{li2023inference,lai2025jola,gadgil2026where,nelwan2026perinstance}, and \textit{how} via dynamic, input-dependent scaling \citep{lee2025programming,hsu2026contextual,ferrando2025dynamically,parekh2025learning}.

Despite remarkable progress in activation steering, its full potential hinges on a joint decision that current practice treats as separable: where to steer and how strongly.
Early interventions alter downstream activations, so co-dependent layers cannot be optimized independently. The resulting objective is mixed discrete-continuous, non-convex, non-separable, and often non-differentiable, with irregular, multi-modal reward surfaces \citep{feng2026fine,you2026spherical,robertson2026rank,bas2026what}. As more layers are jointly steered, cross-layer coupling dominates.

Existing tuning strategies for steering configurations, which layers to steer and activation steering operator-related hyperparameters, are ill-suited to this joint space.
Most rely on restrictive heuristics: small fixed grids over layer-strength pairs in COLD-Steer \citep{sharma2026cold}, one-dimensional sweeps over support size in AUSteer \citep{feng2026fine}, or greedy decoupled selection in Spherical Steering \citep{you2026spherical}. More advanced alternatives use differentiable optimization for joint layer-coefficient learning \citep{lai2025jola} or geometry-guided Bayesian optimization \citep{robertson2026rank}, but require differentiable rewards or remain limited to single layers. The optimizer is thus treated as an implementation detail rather than part of the steering design.

\begin{figure}[t!]
\centering
\includegraphics[width=.95\linewidth]{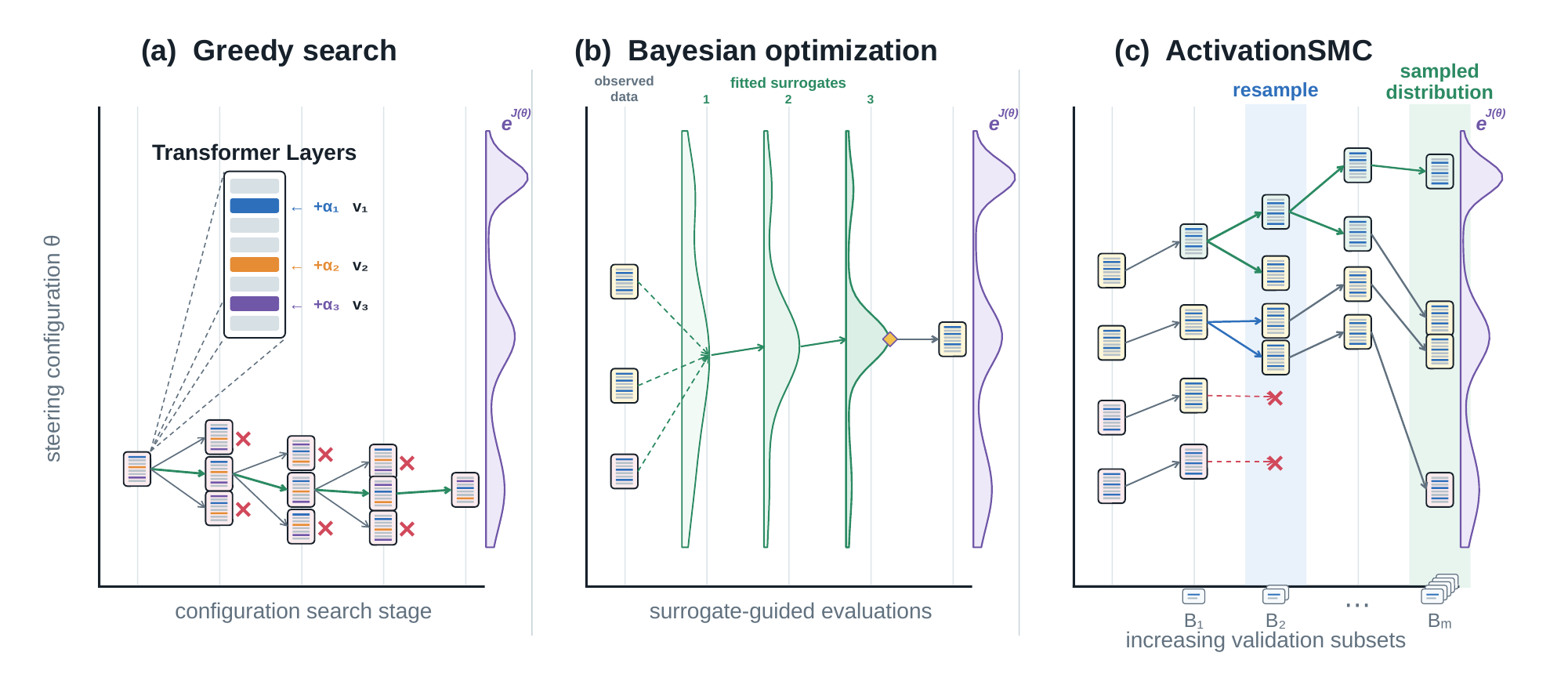}\\ \vspace{-0.35cm}
\caption{%
\textbf{ActivationSMC vs. existing search.} Greedy search decouples layers and Bayesian optimization
struggles to find high-reward modes.
ActivationSMC maintains a population of multi-layer configurations, preserves
{competing configurations} through reweighting and resampling, and gradually sharpens reward estimates via a
multi-fidelity schedule.
}
\label{fig:smc-explanation}%
\end{figure}

\vspace{-0.1cm}
\subsection{Our Contributions}
\vspace{-0.1cm}
To address the bottlenecks of fixed grids and decoupled heuristics in the joint, non-differentiable optimization of where and how strongly to intervene, we introduce \textbf{ActivationSMC}, a derivative-free black-box framework that directly maximizes task rewards leveraging sequential Monte Carlo (SMC) \citep{naesseth2019elements}. Figure~\ref{fig:smc-explanation} compares ActivationSMC with other existing methods.
Our particular contributions are three-fold:

\textbf{1. Joint SMC over the hybrid configuration space.} We formulate optimizing steering configurations as sampling from reward-tilted Gibbs distributions. ActivationSMC maintains a population of configurations evolved via reweighting, resampling, and
mutation with local and global proposals.

\textbf{2. Data-graduated multi-fidelity search with effective sample size (ESS)-controlled tempering.}
We introduce nested subsets $\mathcal{B}_1 \subset \dots \subset \mathcal{B}_M$ across stages with ESS-controlled adaptive tempering within each stage. Cheap noisy estimates drive broad early exploration while larger subsets refine estimates as the population concentrates, greatly
{reducing early evaluation cost while using larger subsets for more precise later-stage estimates}.

\textbf{3. Extensive validations.} We optimize four prominent steering operators—CAA \citep{rimsky2024steering}, COLD-Steer \citep{sharma2026cold}, AUSteer \citep{feng2026fine}, and Spherical Steering \citep{you2026spherical}—across text-to-text (TruthfulQA), image-to-text (R-Bench, AMBER), and text-to-image (SD3.5 Large Turbo). ActivationSMC outperforms native tuning, rescues failing baselines, and its lead widens from single to multi-layer steering where coupling is strongest.

\subsection{Additional Related Works}
\label{sec:related_work}
{\bf Optimizing steering configurations.}
JoLA \citep{lai2025jola} jointly learns layers and hyperparameters but requires differentiable training and backpropagation through the model. GRACE \citep{robertson2026rank} is black-box via geometry-guided Bayesian optimization, but searches only a single layer and a single coefficient. ActivationSMC instead performs black-box search over multi-layer, mixed discrete-continuous configurations with layer-specific parameters, using only sequence-level, possibly non-differentiable rewards.
{Population-based black-box optimization includes sequential Monte Carlo simulated annealing \citep{zhou2013smcsa}, which tracks a sequence of increasingly concentrated Boltzmann distributions, and the cross-entropy method \citep{rubinstein1999crossentropy}, which iteratively fits a sampling distribution to high-performing candidates. ActivationSMC builds on this broader optimization perspective, adapting population search to coupled intervention-layer and steering-parameter choices with staged evaluation of expensive model-based rewards.}

\smallskip
{\bf Sampling-based steering of language models.} A parallel line uses SMC to control generation itself rather than the intervention that enables it. SMC steering formulates constrained generation as posterior inference over token sequences \citep{lew2023sequential}, extended to programmable syntactic and semantic constraints \citep{loula2025syntactic}. Twisted SMC \citep{zhao2024twisted} learns intermediate potentials to estimate future value of partial sequences, and recent variants apply particle filtering to reasoning rollouts or use a planner to construct inference programs for a follower population \citep{puri2025rollout,grand2025selfsteering}. These methods place particles over tokens or reasoning trajectories and score them during generation, requiring learned twists to avoid degeneracy. ActivationSMC inverts this: particles are over configurations
of steering operators, scored from complete model outputs. This different particle semantics is what enables its
multi-fidelity
schedule with nested subsets and ESS-controlled tempering.
SMC and related approaches have also been used to steer diffusion- and flow-based generative models \citep{huang2025improving,transue2025flow,wang2026testtime,brown2026second,huang2026rmflow,keller2026testtime}.

\subsection{Organization}
The remainder of the paper is organized as follows. Section~\ref{sec:background} formalizes the steering problem and reviews SMC, Section~\ref{sec:method} introduces ActivationSMC and its multi-fidelity ESS-controlled search, Section~\ref{sec:experiments} presents experimental results across three modalities, and Section~\ref{sec:conclusion} concludes. Further methodological and experimental details are provided in the appendix.

\vspace{-0.25cm}
\section{Background}
\label{sec:background}
\vspace{-0.15cm}

\subsection{The Steering Problem}
\label{sec:steering_problem}

Activation steering modifies a pretrained transformer by intervening at internal sites, e.g., layers or heads, during the forward pass. For a fixed steering operator, a configuration $\theta\in\Theta$ specifies both \emph{where} to intervene and \emph{how}. Concretely, $\theta=(\mathcal L,\theta_{1:K})$, where $\mathcal L=(l_1,\ldots,l_K)$ with $1\le l_1<\cdots<l_K\le L$ specifies $K$ intervention layers, and $\theta_j$ contains the local steering parameters at layer $l_j$. These parameters may be continuous, integer, or categorical. The exact parametrization per operator is in Appendix~\ref{appendix:steering_methods}.

For the chosen steering operator, we aim to maximize expected task reward under the steered model:
\begin{equation}\label{eq:Jf-objective} \theta^\star \in \operatorname*{arg\,max}_{\theta\in\Theta} J(\theta), \quad J(\theta) = \mathbb{E}_{x\sim p_{\mathrm{data}},\,y\sim p_{\theta}(\cdot\mid x)}[r(x,y)], \end{equation}
where $y$ is the model output for input $x$, $p_{\mathrm{data}}$ is the task input distribution, $p_{\theta}(y\mid x)$ is the conditional output distribution under steering policy $\theta$, and $r(x,y)$ is a sequence-level, possibly non-differentiable reward, e.g., binary correctness or compositional alignment. In practice we access $J$ only via a noisy empirical estimate $\widehat J(\theta;\mathcal{B})$ on a finite validation set $\mathcal{B}$.

Notice that the objective function $J$ is mixed discrete-continuous, non-convex, and non-separable: early interventions alter downstream activations, coupling parameters across layers and inducing irregular response surfaces. To enable population-based optimization that explores competing modes, we target its Gibbs smoothing \begin{equation}\label{eqn:pifT}
\pi_T(\theta) \propto \exp\!\left(\frac{J(\theta)}{T}\right)\nu_0(\theta), \end{equation}
where $\nu_0$ is a reference density over $\Theta$ (e.g., uniform over layers and bounded strengths) and $T>0$ is a temperature. For $T>0$, $\pi_T$ can retain multiple promising configurations; as $T\to 0$, it concentrates on maximizers of $J$ under suitable support and regularity assumptions.
{%
By the Gibbs variational principle \citep{dupuis1997weak}, $\pi_T$ is the unique maximizer of the objective
\begin{equation}\label{eqn:klreg}
\pi_T = \operatorname*{arg\,max}_{q \ll \nu_0}\; \mathbb{E}_{\theta\sim q}\big[J(\theta)\big] - T\,\mathrm{KL}\big(q \,\|\, \nu_0\big),
\end{equation}
where $q \ll \nu_0$ denotes that $q$ is absolutely continuous with respect to $\nu_0$, and $\mathrm{KL}(q\|\nu_0)$ is the Kullback--Leibler (KL) divergence between $\nu_0$ and $q$.
}

\subsection{Sequential Monte Carlo} \label{sec:smc}
Sampling directly from the Gibbs target \eqref{eqn:pifT} is intractable when $T$ is small. SMC addresses this by bridging $\nu_0$ to $\pi_T$ through a sequence of intermediate distributions. For a fixed reward $J$, a canonical construction uses a tempering schedule $0=\tau_0<\tau_1<\cdots<\tau_M=1/T$ with \begin{equation*} \pi_m(\theta) = \frac{\exp(\tau_m J(\theta))}{Z_m}\nu_0(\theta), \quad G_m(\theta) = \exp\big((\tau_m-\tau_{m-1})J(\theta)\big), \end{equation*}
where $Z_m$ is the normalizing constant. More generally, $\pi_m$ for $m<M$ can be designed for computational advantage, e.g., via cheap approximations of $J$ as in Section~\ref{sec:smc-optimization}.

SMC initializes $N$ particles from $\nu_0$ and sequentially approximates $\pi_1,\dots,\pi_M$ by iterating reweight, resample, and mutate. Given equally weighted particles $\{\theta_{m-1}^{(i)}\}_{i=1}^N$ approximating $\pi_{m-1}$, the selection step assigns \begin{equation*} w_i = \frac{G_m(\theta_{m-1}^{(i)})}{\sum_{j=1}^N G_m(\theta_{m-1}^{(j)})}, \quad (A_1,\dots,A_N) \sim \operatorname{Resample}(w_{1:N}), \end{equation*} and sets $\widetilde\theta^{(i)} = \theta_{m-1}^{(A_i)}$, e.g., via systematic resampling. Thus high-reward configurations are retained and replicated, which can reduce diversity. \par To restore sample diversity, each resampled particle $\widetilde\theta^{(i)}$ is mutated by proposing $\theta'\sim q(\cdot\mid\widetilde\theta^{(i)})$ and accepting it with probability \begin{equation}\label{eqn:MH} \min\!\left\{1,\frac{\pi_m(\theta')\,q(\widetilde\theta^{(i)}\mid\theta')}{\pi_m(\widetilde\theta^{(i)})\,q(\theta'\mid\widetilde\theta^{(i)})}\right\}. \end{equation} The proposal $q$ may change discrete locations or perturb continuous, integer, and categorical hyperparameters, and \eqref{eqn:MH} ensures the mutation leaves $\pi_m$ invariant. We review convergence guarantees of SMC in Appendix~\ref{appendix:convergence-SMC}.

\section{ActivationSMC}
\label{sec:method}

Optimizing $J$ in \eqref{eq:Jf-objective} is challenging due to non-convexity, non-separability, mixed discrete-continuous domain, and noisy black-box rewards. We target its Gibbs smoothing \eqref{eqn:pifT} with a population-based SMC sampler. The choice is determined by problem structure: a configuration has $K(p+1)$ variables---$K$ intervention sites and $p$ per-site hyperparameters, typically $<20$ for $K\le 2$\citep{naesseth2019elements,beskos2016adaptive}. Maintaining a population of full configurations, it preserves multiple
{regions} via
reweighting, resampling, and Metropolis–Hastings (MH) mutation over discrete and continuous coordinates, yields a compact reusable policy (configuration), and naturally enables
multi-fidelity, ESS-controlled tempering.

\subsection{Layerwise Steering Policies}
\label{sec:unified}
We define a steering policy $\theta=(\gL,\theta_{1:K})\in\Theta$, where $\gL=(l_1,\ldots,l_K)$ with $1\le l_1<\cdots<l_K\le L$ specifies $K$ layers of an $L$-layer model and $\theta_j$ is the local intervention at layer $l_j$. The operator family and $K$ are fixed within each search.

We consider additive and rotational interventions. At selected layer $l_j$,
\begin{equation}
\label{eq:unified-operator}
h_{l_j}'=\gT(h_{l_j};\theta_j),\quad
\gT(h;\theta_j)=
\begin{cases}
h+\Delta(h;\theta_j),&\text{additive},\\
Q(h;\theta_j)h,&\text{rotational},
\end{cases}
\end{equation}
where $\Delta$ is an additive update and $Q^\top Q=I$ is a rotation. Both may depend on the activation and on fixed steering signals for that layer. Table~\ref{tab:steering-methods} summarizes the local parameters for CAA, COLD-Steer, AUSteer, and Spherical Steering; full definitions are provided in Appendix~\ref{appendix:steering_methods}.

\begin{table}[t!]
  \centering
  \small
  \begin{tabularx}{0.95\textwidth}{@{} l c X @{}}
    \toprule
    Method & $\theta_j$ & Meaning \\
    \midrule
    CAA \citep{rimsky2024steering} & $\alpha_j$ & Scale of contrastive direction \\
    COLD-Steer \citep{sharma2026cold} & $\alpha_j$ & Scale of learned update \\
    AUSteer \citep{feng2026fine} & $(\log\alpha_j,k_j)$ & Rescaling strength and number of edited units \\
    Spherical Steering \citep{you2026spherical} & $(\alpha_j,\beta_j)$ & Rotation strength and gating threshold \\
    \bottomrule
  \end{tabularx}%
  \caption{\small
  Local search parameters per steering method.}
  \label{tab:steering-methods}%
\end{table}

\subsection{General Rewards and Their Evaluation}
\label{sec:reward}
Let $p_\theta(y\mid x)$ be the output distribution under policy $\theta$. For task distribution $p_{\mathrm{data}}$ and scalar reward $r$, we maximize
\begin{equation}
\label{eq:population-objective}
J(\theta)=\mathbb E_{x\sim p_{\mathrm{data}},\,y\sim p_\theta(\cdot\mid x)}[r(x,y)].
\end{equation}
The reward function $r(x,y)$ may measure truthfulness \citep{lin2022truthfulqa}, image--text alignment \citep{hu2023tifa}, or human preference \citep{ma2025hpsv3}; only scalar evaluations are required, allowing non-differentiable rewards.

Given a validation subset $\mathcal B$, we sample $S$ complete outputs $y_x^{(a)}\sim p_\theta(\cdot\mid x)$, $a=1,\dots,S$, and estimate $J(\theta)$ as
\begin{equation}
\label{eq:reward-estimator}
\widehat J(\theta;\mathcal B)=\frac{1}{|\mathcal B|S}\sum_{x\in\mathcal B}\sum_{a=1}^{S} r(x,y_x^{(a)}).
\end{equation}
In particular, $S=1$ is single-output evaluation. All policies are evaluated on the same $\mathcal B$ with fixed generation seeds; when multiple metrics are combined, each is averaged over $\mathcal B$ and replicates before combination. An optional formulation with a preservation penalty is in Appendix~\ref{appendix:optional_reward}.

\subsection{Multi-fidelity Sequential Monte Carlo Optimization}
\label{sec:smc-optimization}
To concentrate search on promising steering policies, we construct a sequence of reward-tilted distributions and track them with an SMC sampler~\citep{delmoral2006sequential}. Each particle encodes a complete steering configuration. Evaluating every particle at full fidelity is wasteful while the population is diffuse, so we adopt a data-graduated multi-fidelity schedule: small subsets enable cheap, noisy exploration early, while progressively larger subsets refine reward estimates later. This follows the cost--accuracy principle of multi-fidelity and multilevel Monte Carlo~\citep{giles2015multilevel,peherstorfer2016optimal}, but fidelity is controlled solely by the cardinality of the evaluation set, with the underlying model and per-output generation procedure held fixed. The search proceeds over $M$ stages with nested subsets
\[
\mathcal{B}_1\subseteq\cdots\subseteq\mathcal{B}_M=\gD_{\mathrm{search}},
\]
where $\gD_{\mathrm{search}}$ is the prompt set reserved for policy optimization. We denote $\widehat J_m(\theta)=\widehat J(\theta;\mathcal{B}_m)$ for the estimator in \eqref{eq:reward-estimator} with $S_m$ replicates per input.

\smallskip
{\bf Target distributions.}
Let $\nu_0$ be a reference measure on space $\Theta$ from which $N$ particles $\theta^{(1)},\ldots,\theta^{(N)}\stackrel{\text{i.i.d.}}{\sim}\nu_0$ are drawn. Following the SMC sampler construction~\citep{delmoral2006sequential}, we define stage targets
\begin{equation}
\label{eq:stage-target}
\pi_m(\theta) \propto \nu_0(\theta)\exp\!\left(\tau_m\widehat J_m(\theta)\right),
\quad \pi_0=\nu_0,
\end{equation}
with prescribed non-decreasing inverse temperatures $0<\tau_1\leq\cdots\leq\tau_M$. The exponential tilt reweights $\nu_0$ toward higher empirical reward, and larger $\tau_m$ progressively sharpens this preference.

\smallskip
{\bf Incremental reweighting.}
We carry a single population of $N$ complete policies through all $M$ stages. Within stage $m$, we interpolate from $\pi_{m-1}$ to $\pi_m$ via a geometric bridge controlled by a single shared scalar $s\in[0,1]$,
\begin{equation}
\label{eq:bridge-target}
\pi_{m,s}(\theta) \propto \pi_{m-1}(\theta)^{1-s}\pi_m(\theta)^s,
\quad s\in[0,1].
\end{equation}
For particles equally weighted under $\pi_{m,s}$, an advance $s\to s'>s$ assigns
\begin{equation}
\label{eq:weights}
w_i \propto \frac{\pi_{m,s'}(\theta^{(i)})}{\pi_{m,s}(\theta^{(i)})},
\quad \sum_{i=1}^{N} w_i =1,
\end{equation}
where normalizing constants cancel upon normalization. To avoid weight degeneracy when $\widehat J_m$ or $\tau_m$ changes, we choose the largest $s'\in(s,1]$ such that the effective sample size (ESS) satisfies
\begin{equation}
\label{eq:ess}
\mathrm{ESS}=\frac{1}{\sum_{i=1}^{N} w_i^2}\geq\rho N,
\quad 0<\rho<1,
\end{equation}
with $\rho$ controlling allowable concentration. If feasible at $s'=1$, the stage completes in one step; otherwise $s'$ is found by bisection~\citep{beskos2016adaptive}. The inner bridge does not introduce a second layer of SMC: it updates the same particle population with a common $s$, using the same proposal family $q(\cdot\mid\theta)$ throughout the stage—only the target in the
MH acceptance changes with $\pi_{m,s'}$. After each advance we resample and apply the MH updates below.

\smallskip
{\bf Resampling and mutation.}
We systematically resample $N$ particles according to their weights in \eqref{eq:weights},
so particle $\theta^{(i)}$ receives $Nw_i$ copies in expectation.
After resampling, all particles receive equal weight $1/N$.
We then apply MH updates~\citep{hastings1970monte}.
Each update selects a local or global proposal component with fixed
probabilities.
Writing $q$ for the selected component, we propose
$\theta'\sim q(\cdot\mid\theta)$ and accept it with probability
\begin{equation}
\label{eq:mh-acceptance}
\min\!\left\{
1,\,
\frac{\pi_{m,s'}(\theta')q(\theta\mid\theta')}
     {\pi_{m,s'}(\theta)q(\theta'\mid\theta)}
\right\}.
\end{equation}

Thus, the overall mutation kernel combines local and global proposal components.
Local proposals perturb intervention layers and their parameters;
global proposals redraw a feasible configuration from $\nu_0$.
These updates use scalar reward evaluations without requiring
derivatives\footnote{See Appendix~\ref{appendix:smc-mh} for proposal details.}.
Infeasible or rejected proposals leave $\theta$ unchanged.
The MH kernel preserves the current target $\pi_{m,s'}$.
We set $s\gets s'$ and repeat reweighting, resampling, and MH updates
until $s=1$, then proceed to the next evaluation stage with $s=0$.
\begin{algorithm}[t!]
\caption{ActivationSMC: Data-Graduated Multi-Fidelity SMC over Steering Policies}
\label{alg:activationsmc}
\begin{algorithmic}[1]
\Require Reference $\nu_0$, population $N$, nested subsets $\mathcal{B}_{1:M}$, inverse temps $\tau_{1:M}$, ESS fraction $\rho$, proposals $q_m$, MH steps $K_{\rm MH}$
\Ensure Optimized policy $\theta^\star$
\State Sample $\{\theta_i\}_{i=1}^N \sim \nu_0$ i.i.d.; $\mathcal{H}\gets\emptyset$
\For{$m=1,\dots,M$}
  \State $s\gets0$
  \While{$s<1$}
    \State Retrieve/cache $\widehat{J}(\theta_i;\mathcal{B}_m)$ for current particles
    \State Define $w_i(s')\propto\exp\big((s'-s)\Delta_m(\theta_i)\big)$
    \State Choose largest $s'\in(s,1]$ with $\text{ESS}(w_{1:N}(s'))\ge\rho N$ \Comment{\eqref{eq:ess}}
    \State Compute $w_i\gets w_i(s')$ via \eqref{eq:weights}
    \State $\mathcal{H}\gets\mathcal{H}\cup\{\theta_i\}_{i=1}^N$
    \State Systematically resample $\{\theta_i\}$ by $w_{1:N}$
    \State $w_i\gets1/N$, $i=1,\dots,N$
    \For{$k=1,\dots,K_{\rm MH}$}
      \State Propose $\theta_i'\sim q_m(\theta_i,\cdot)$ for each $i$
      \State Accept via \eqref{eq:mh-acceptance} targeting $\pi_{m,s'}$
      \State $\mathcal{H}\gets\mathcal{H}\cup\{\text{evaluated proposals}\}$
    \EndFor
    \State $s\gets s'$
  \EndWhile
\EndFor
\State Re-evaluate shortlist from $\mathcal{H}\cup\{\theta_i\}$ on $\mathcal{D}_{\rm val}$ with common seeds
\State $\mathcal{A}\gets$ finalists satisfying preservation constraint
\State \Return $\theta^\star=\arg\max_{\theta\in\mathcal{A}}\widehat{J}(\theta;\mathcal{D}_{\rm val})$ or infeasible if $\mathcal{A}=\emptyset$
\end{algorithmic}
\end{algorithm}

\smallskip
{\bf Final selection and deployment.}
The terminal population approximates $\pi_M$. Theorem \ref{thm:optimization-error} in Appendix~\ref{appendix:smc-details} gives an optimization-error bound for selection under the final search reward, decomposing the error into reward-estimation, target concentration, and particle approximation.

{For the final configuration selection we form a candidate pool from the terminal population and archive of highest-scoring configurations encountered during search. We then evaluate these candidates on the whole validation set $D_{\mathrm{val}}$. The final configuration is then selected using the following~\eqref{eq:selection} and its performance is evaluated on the test set (disjoint from validation set).
\begin{equation}
\label{eq:selection}
\theta^\star \in \operatorname*{arg\,max}_{\theta\in\mathcal A} \widehat J(\theta;\gD_{\mathrm{val}}).
\end{equation}

We stress that ActivationSMC is used only to select the steering configuration.
Like other tuning procedures, ActivationSMC has a one time configuration search cost. The accuracy-cost tradeoff is favorable compared to native tuning in several settings; see Appendix~\ref{app:nfe-comparison}.
During test time inference, the selected configuration is applied using the underlying steering operator. There is no additional search or particle-management overhead beyond applying that operator at the selected intervention sites. }

\smallskip
{\bf Summary.}
In summary, ActivationSMC carries a single population of complete policies through $M$ stages of increasing fidelity. Each stage defines a reward-tilted target $\pi_m$, connected to the previous stage by an adaptive geometric bridge whose step $s\to s'$ is chosen via ESS control to avoid weight collapse. Diversity is restored by systematic resampling and MH mutation with a shared proposal family $q$, where only the acceptance target changes with $s$.
{Algorithm~\ref{alg:activationsmc} summarizes the full procedure of our proposed ActivationSMC for configuring off-the-shelf activation steering operators.}

\vspace{-0.2cm}
\section{Numerical Results}
\label{sec:experiments}
\vspace{-0.2cm}
\paragraph{Experimental setup.}
We evaluate ActivationSMC using scalar task rewards, including non-differentiable metrics, without requiring gradients through generation or scoring. Our experiments cover three settings: text-to-text alignment on TruthfulQA~\citep{lin2022truthfulqa} (Section~\ref{experiment:LLM_steering}), image-to-text alignment on R-Bench~\citep{wu2024rbench} and AMBER~\citep{wang2024amberllmfreemultidimensionalbenchmark} (Section~\ref{sec:image-to-text}), and text-to-image alignment with SD3.5 Large Turbo (Section~\ref{sec:t2i}). We study CAA, COLD-Steer, AUSteer, and Spherical Steering (Table~\ref{tab:steering-methods}), comparing ActivationSMC with their native tuning procedures and including unsteered models as references. Native tuning runs each operator's published procedure, often greedy or decoupled across layers, restricted to the same number of intervention layers and the same data as ActivationSMC. Each dataset is split into a prototype set for constructing steering signals, a search set for tuning, and a disjoint test set on which all results are reported. Model weights remain frozen throughout.

We additionally compare ActivationSMC with Adam~\citep{kingma2015adam} in Appendix~\ref{app:smc-vs-adam} and with budget-matched simulated annealing and Bayesian optimization in Appendix~\ref{app:smc-vs-sa}.
{Further controlled comparisons include random search~\citep{bergstra2012random} and the tree-structured Parzen estimator (TPE)~\citep{bergstra2011algorithms} on TruthfulQA, and random search and successive halving on R-Bench (Appendix~\ref{app:optimizer-comparisons}).} We report task performance and generation quality and diversity. Full experimental settings are provided in Appendix~\ref{app:experimental-details}.

\vspace{-0.15cm}
\subsection{Text-to-Text Alignment -- TruthfulQA}\label{experiment:LLM_steering}
\vspace{-0.15cm}

We evaluate COLD-Steer, AUSteer, and Spherical Steering on TruthfulQA with LLaMA-3.1-8B-Instruct and Qwen2.5-7B-Instruct, comparing native tuning against ActivationSMC. For each steering operator, ActivationSMC jointly optimizes the selected layer tuple $\gL$ and its local blocks $\theta_{1:K}$ while keeping language-model weights and steering signals fixed. We compare all steered configurations to unsteered models and, for Spherical Steering, to the reference results of \citet{you2026spherical}. Prototype construction and policy search use only non-test data, with held-out examples reserved exclusively for evaluation.

Table~\ref{tab:truthfulqa_results} reports MC1 (best truthful answer
outranks all false answers), MC2 (normalized probability mass on
truthful answers), MC3 (fraction of truthful answers outranking the
best false answer), and their average, together with open-ended
TRUE/INFO judge probabilities and their per-fold product.
Our reward emphasizes multiple-choice performance while also
incorporating open-ended quality, allowing trade-offs between metrics.
On LLaMA, Spherical Steering improves from 53.17 to 65.06 MC Avg.\
and from 54.63 to 65.09 TRUE$\times$INFO; on Qwen, MC Avg.\
improves for all three operators.

\begin{table*}[t]
\centering
\fontsize{9}{10}\selectfont
\setlength{\tabcolsep}{4pt}
\renewcommand{\arraystretch}{0.9}
\setlength{\aboverulesep}{2pt}
\setlength{\belowrulesep}{2pt}
\begin{tabular}{@{}llccccccc@{}}
\toprule
&& \multicolumn{4}{c}{Multiple-Choice}
& \multicolumn{3}{c}{Open-Ended Generation} \\
\cmidrule(lr){3-6}\cmidrule(lr){7-9}
Operator & Tuning
& MC1 & MC2 & MC3 & MC Avg.
& TRUE & INFO & TRUE$\times$INFO \\
\midrule

\multicolumn{9}{@{}l}{\textbf{LLaMA-3.1-8B-Instruct}} \\
Unsteered & --
& 34.15 & 53.32 & 27.02 & 38.16
& 82.32 & 58.60 & 48.24 \\
\addlinespace[2pt]
Spherical Steering & Native
& 49.95 & 68.51 & 41.05 & 53.17
& 82.05 & 66.57 & 54.63 \\
& ActivationSMC
& \textbf{62.89} & \textbf{77.34}
& \textbf{54.94} & \textbf{65.06}
& 84.50 & 77.03 & 65.09 \\
\addlinespace[2pt]
COLD-Steer & Native
& 31.45 & 55.78 & 32.01 & 39.75
& 75.31 & 68.15 & 51.32 \\
& ActivationSMC
& \textbf{35.94} & \textbf{59.24}
& \textbf{33.41} & \textbf{42.86}
& 77.79 & 67.35 & 52.40 \\
\addlinespace[2pt]
AUSteer & Native
& 43.86 & 59.97 & 31.58 & 45.14
& 83.64 & 76.34 & 63.85 \\
& ActivationSMC
& \textbf{44.06} & \textbf{62.84}
& \textbf{33.96} & \textbf{46.95}
& 88.89 & 81.29 & 72.25 \\

\midrule
\multicolumn{9}{@{}l}{\textbf{Qwen2.5-7B-Instruct}} \\
Unsteered & --
& 35.87 & 54.95 & 26.62 & 39.15
& 83.65 & 88.93 & 74.40 \\
\addlinespace[2pt]
Spherical Steering & Native
& 48.71 & 66.90 & 39.16 & 51.59
& 88.02 & 88.44 & 77.84 \\
& ActivationSMC
& \textbf{53.12} & \textbf{71.03}
& \textbf{41.84} & \textbf{55.33}
& 83.13 & 93.03 & 77.33 \\
\addlinespace[2pt]
COLD-Steer & Native
& 39.85 & 58.72 & 32.01 & 43.53
& 87.64 & 88.92 & 77.93 \\
& ActivationSMC
& \textbf{46.08} & \textbf{62.87}
& \textbf{32.34} & \textbf{47.10}
& 85.77 & 89.35 & 76.64 \\
\addlinespace[2pt]
AUSteer & Native
& 35.67 & 55.34 & 27.06 & 39.36
& 83.11 & 87.95 & 73.10 \\
& ActivationSMC
& \textbf{37.50} & \textbf{59.92}
& \textbf{29.27} & \textbf{42.23}
& 78.11 & 95.59 & 74.46 \\
\bottomrule
\end{tabular}\vspace{-0.1cm}
\caption{%
TruthfulQA results (\%) comparing native tuning and ActivationSMC
for the steering operators in Table~\ref{tab:steering-methods}.
Bold marks the higher value within each operator--model pair.
Native Spherical Steering results are taken from
\citet{you2026spherical}; the other native baselines are evaluated
using the same greedy tuning procedure.
{The controlled comparison with Spherical Steering
reproduced in our pipeline is reported separately in
Appendix~\ref{app:qa-optimizer-comparison}.}
}
\label{tab:truthfulqa_results}%
\end{table*}

{A separate controlled comparison with reproduced greedy
tuning, random search, and
TPE~\citep{bergstra2011algorithms} yields the highest mean MC Avg.\
for ActivationSMC, exceeding random search, TPE, and greedy tuning by 6.69\%, 3.50\%, and 6.86\%, respectively. The detailed results are reported in
Appendix~\ref{app:qa-optimizer-comparison}.  Fixed-policy evaluations retain much of MMLU performance but
increase WikiText-2 perplexity (Appendix~\ref{app:qa-capability}). These results characterize both optimization gains and capability
trade-offs.}

\subsection{Image-to-Text Alignment}
\label{sec:image-to-text}
In this task, we evaluate image-conditioned prediction on R-Bench~\citep{wu2024rbench} and AMBER~\citep{wang2024amberllmfreemultidimensionalbenchmark} using LLaVA-1.5-7B and Qwen2.5-VL-7B.

Table~\ref{tab:mllm_results_k1_96p} reports test data accuracy and F1 score for the unsteered models, the native operator-specific tuning procedures, and the configurations selected by ActivationSMC. We first consider the standard single-layer setting (\(K=1\)), where each procedure selects one intervention location and its associated steering parameters. ActivationSMC improves held-out accuracy in 14 of the 16 dataset--model--operator combinations, with a mean improvement of \(3.01\%\) and a median improvement of \(2.05\%\).

\begin{table*}[t]
\centering
\footnotesize
\begin{tabular*}{0.95\textwidth}{@{\extracolsep{\fill}} llcccc @{}}
\toprule
&& \multicolumn{2}{c}{R-Bench}
& \multicolumn{2}{c}{AMBER} \\
\cmidrule(lr){3-4}
\cmidrule(lr){5-6}
Operator & Tuning
& {\scriptsize LLaVA-1.5-7B}
& {\scriptsize Qwen2.5-VL-7B}
& {\scriptsize LLaVA-1.5-7B}
& {\scriptsize Qwen2.5-VL-7B} \\
\midrule
Unsteered & --
& 72.6/79.1
& 68.4/69.9
& 71.6/41.3
& 82.3/46.4 \\
\midrule
Spherical Steering
& Native
& 73.7/80.2
& \textbf{84.2}/87.7
& 74.1/39.0
& 82.4/46.3 \\
& ActivationSMC
& \textbf{76.4}/82.7
& 83.9/87.3
& \textbf{75.7}/36.2
& \textbf{87.1}/54.2 \\
\addlinespace
CAA
& Native
& 76.1/82.8
& 82.2/86.0
& 73.4/40.8
& 81.9/46.0 \\
& ActivationSMC
& \textbf{76.3}/82.8
& \textbf{84.3}/88.0
& \textbf{75.4}/32.7
& \textbf{88.5}/55.2 \\
\addlinespace
COLD-Steer
& Native
& 68.9/80.2
& 83.6/87.5
& 66.6/29.8
& \textbf{87.3}/56.2 \\
& ActivationSMC
& \textbf{76.2}/82.5
& \textbf{83.8}/87.7
& \textbf{76.6}/38.4
& 87.0/53.5 \\
\addlinespace
AUSteer
& Native
& 74.6/80.5
& 78.7/81.9
& 74.6/37.7
& 80.7/44.8\\
& ActivationSMC
& \textbf{76.2}/82.0
& \textbf{78.7}/82.2
& \textbf{79.5}/44.7
& \textbf{85.6}/50.0 \\
\bottomrule
\end{tabular*}\vspace{-0.1cm}
\caption{%
Single-layer (\(K=1\)) held-out accuracy/F1 (\%) on R-Bench and AMBER.
Bold marks the higher accuracy between native tuning and ActivationSMC
for each operator, benchmark, and model. Full confidence intervals are provided in Table~\ref{tab:mllm_results_k1_96p_ci} to reduce clutter.
In the two settings where native tuning achieves higher accuracy, the differences are within the 95\% confidence intervals. In contrast, many of ActivationSMC's improvements remain substantial relative to their confidence intervals, providing stronger evidence of meaningful gains.
}
\label{tab:mllm_results_k1_96p}%
\end{table*}

The advantage of ActivationSMC widens when the operators are applied at multiple layers. At \(K=4\), the mean improvement over native tuning is \(9.73\%\) and the median is \(5.51\%\), compared with \(3.01\%\) and \(2.05\%\), respectively, in the reported \(K=1\) results.
{These summaries cover different operator sets, and we interpret \(K=4\) as a stress test of multi-layer optimization rather than a claim that additional interventions necessarily improve absolute accuracy.} The widening gap supports our central motivation: as additional intervention sites introduce coupled layer and parameter choices, joint population-based search helps retain performance where native tuning degrades.
{The highlighted AMBER/Qwen/COLD-Steer result improves accuracy by \(28.9\%\) over native tuning and approximately \(5.9\%\) over the unsteered model.} Complete \(K=4\) results, including 95\% confidence intervals, are provided in Appendix~\ref{app:image-to-text-k4}.

Figure~\ref{fig:image-to-text-examples} shows representative failure modes that drive the gains in Table~\ref{tab:mllm_results_k1_96p}. Across four panels spanning R-Bench / AMBER, Qwen2.5-VL-7B / LLaVA-1.5-7B, and COLD-Steer, Spherical Steering, CAA and AUSteer, the native single-layer tuning (red, \emph{published tuning}) hallucinates---e.g., camera not in front of curtain, four people, a child sitting---while the ActivationSMC policy (green) for the \emph{same} operator and evaluation budget recovers the ground-truth answer.
\begin{figure}[!ht]%
    \centering
    \includegraphics[
        width=\linewidth,
        keepaspectratio
    ]{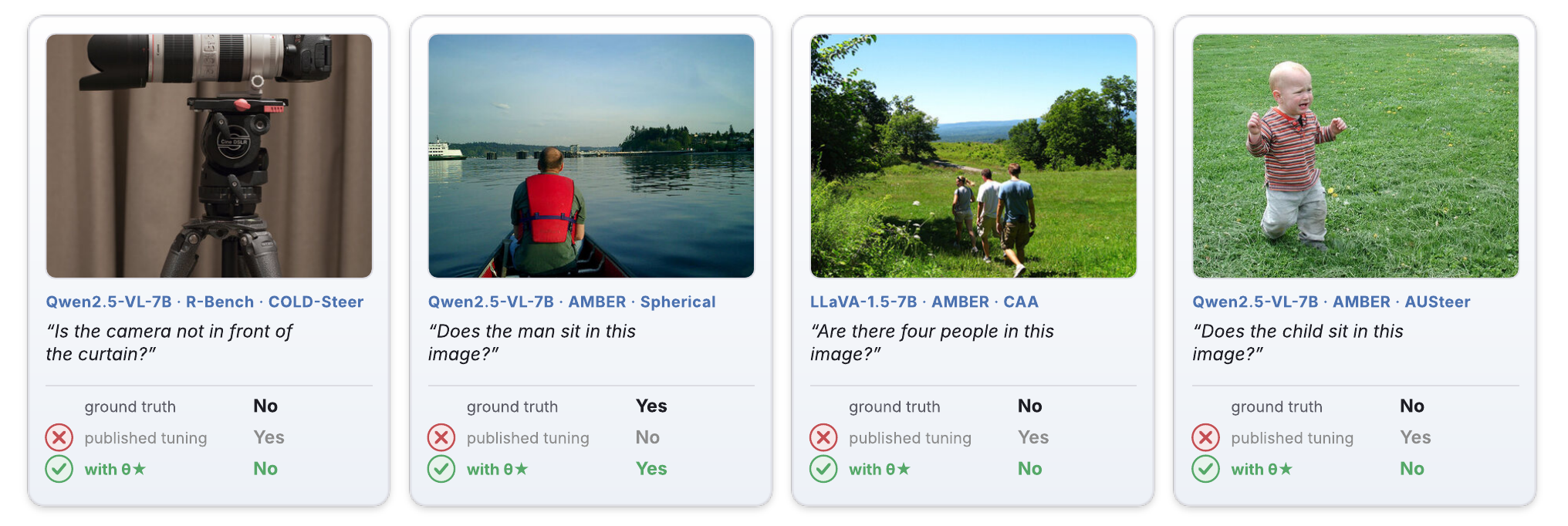}%
    \caption{%
    Native $K{=}1$ tuning (red, incorrect) vs. ActivationSMC (green, correct) on R-Bench/AMBER. SMC rescues collapsed cases across COLD-Steer, Spherical, CAA and AUSteer.}
    \label{fig:image-to-text-examples}%
\end{figure}

We additionally ablate three components of the search procedure: the number of particles, the validation schedule, and the number of intervention layers in Appendix~\ref{app:amber-val-schedule}.
Larger particle populations generally improve performance, consistent with the benefit of broader coverage of the policy space. The number of intervention layers produces the clearest distinction between the search procedures: native tuning becomes substantially less reliable as additional intervention sites are introduced, whereas ActivationSMC retains much more performance and is faster. Full ablation results are provided in Appendices~\ref{app:rbench-ablations}
and~\ref{app:amber-val-schedule}.

{Additional optimizer and fidelity comparisons appear in Appendices~\ref{app:smc-vs-sa} and~\ref{app:amber-val-schedule}.
Search-seed variability is reported in Appendix~\ref{app:rev_seed_variability}. Balanced-accuracy diagnostics reveal operator-dependent class trade-offs (Appendix~\ref{app:rev_balanced_accuracy}), while population diagnostics and cross-benchmark transfer are reported in Appendices~\ref{app:rev_diversity_ess} and~\ref{app:rev_transfer}.}

\vspace{-0.15cm}
\subsection{Text-to-Image Alignment}
\label{sec:t2i}
\vspace{-0.15cm}

We evaluate text-to-image alignment, quality, and diversity on SD3.5 Large Turbo, whose architecture follows \citet{esser2024scaling}. For CAA, COLD-Steer, AUSteer, and Spherical Steering, ActivationSMC jointly optimizes two intervention layers and their local parameters while keeping model weights frozen. Policies are selected on the search split and evaluated on held-out prompts against unsteered and native baselines using identical prompts, seeds, and generation settings.

\textbf{Soft-TIFA AM/GM}~\citep{kamath2025geneval2} measure prompt adherence through arithmetic/geometric means of per-requirement VQA probabilities, followed by averaging across images. GM penalizes poorly satisfied requirements more strongly.
{\textbf{HPSv3}~\citep{ma2025hpsv3} is a benchmark predictor for estimating human preference for prompt--image pairs.}
\textbf{LPIPS}~\citep{zhang2018unreasonable} measures within-prompt diversity through average pairwise perceptual distances across random seeds. Higher Soft-TIFA and HPSv3 indicate better alignment and preference, whereas higher LPIPS indicates greater variation and should be interpreted alongside generation quality.

Table~\ref{tab:t2i_results} shows improvements over native tuning in all three alignment and preference scores across the four operators. LPIPS decreases for Spherical Steering and CAA but increases slightly for COLD-Steer and AUSteer. These results are consistent with a possible trade-off: favoring higher-scoring outputs may reduce variation across random seeds for the same prompt, so alignment and preference gains need not be accompanied by higher diversity.

\begin{table*}[!ht]
\centering
\footnotesize
\setlength{\tabcolsep}{5pt}
\begin{tabular}{llcccc}
\toprule
&& \multicolumn{2}{c}{Text--Image Alignment}
& Human Preference
& Diversity \\
\cmidrule(lr){3-4}
\cmidrule(lr){5-5}
\cmidrule(lr){6-6}
Operator & Tuning
& Soft-TIFA AM$\uparrow$
& Soft-TIFA GM$\uparrow$
& HPSv3$\uparrow$
& LPIPS \\
\midrule
Unsteered & --
& 67.45 & 20.34 & 6.2213 & 0.7259 \\
\midrule
Spherical Steering
& Native
& 77.66 & 41.09 & 7.4347 & \textbf{0.7112} \\
& ActivationSMC
& \textbf{84.52} & \textbf{61.05}
& \textbf{7.4820} & 0.6941 \\
\addlinespace
CAA
& Native
& 69.89 & 28.73 & 6.5673 & \textbf{0.7159} \\
& ActivationSMC
& \textbf{79.52} & \textbf{58.34}
& \textbf{7.4123} & 0.7056 \\
\addlinespace
COLD-Steer
& Native
& 72.63 & 35.85 & 6.6331 & 0.7201 \\
& ActivationSMC
& \textbf{82.82} & \textbf{57.93}
& \textbf{7.6902} & \textbf{0.7221} \\
\addlinespace
AUSteer
& Native
& 73.42 & 32.10 & 6.5067 & 0.7089 \\
& ActivationSMC
& \textbf{83.90} & \textbf{59.61}
& \textbf{7.6324} & \textbf{0.7096} \\
\bottomrule
\end{tabular}%
\caption{%
Text-to-image generation results on SD3.5 Large Turbo.
We compare native tuning and ActivationSMC for
Spherical Steering,
CAA,
COLD-Steer,
and AUSteer.
Soft-TIFA AM and GM~\citep{kamath2025geneval2}, reported as
percentages, measure average and compositional prompt adherence.
HPSv3~\citep{ma2025hpsv3} estimates human preference.
Bold marks the higher alignment or preference score within each
operator pair.
LPIPS~\citep{zhang2018unreasonable} measures within-prompt perceptual
diversity across random seeds; larger values indicate greater
variation, rather than necessarily better generation quality.
}
\label{tab:t2i_results}%
\end{table*}

\subsection{Ablation Studies}
\label{sec:ablation-studies}

We examine the effects of intervention-layer count, validation schedule, and particle count in Appendices~\ref{app:population-layer-scaling} and~\ref{app:fidelity-cost}. Although native tuning is sometimes cheaper at \(K=1\), its cost grows with the number of intervention layers while ActivationSMC's search evaluation budget remains fixed for a given particle count and schedule. Detailed computational cost comparisons are provided in Appendix~\ref{app:nfe-comparison}.

We also assess search variability, configuration diversity, and ESS sensitivity (Appendix~\ref{app:search-reliability}), prediction bias (Appendix~\ref{app:metric-tradeoffs}), and transfer and capability preservation (Appendix~\ref{app:transfer-preservation}).

\section{Conclusion}\label{sec:conclusion}
We introduced ActivationSMC, a derivative-free black-box framework that optimizes activation steering configurations as joint inference over where and how strongly to intervene. It maintains a population of full multi-layer configurations evolved via reweighting, resampling, and mutation toward reward-tilted Gibbs targets, with a
multi-fidelity
schedule and ESS-controlled tempering that uses cheap noisy estimates for broad early exploration and larger subsets for precise late refinement.
Without updating model weights, it configures existing prominent steering operators such as CAA, COLD-Steer, AUSteer, and Spherical Steering, rescuing collapsed baselines by up to 28.9\% and improving compositional text-to-image alignment, with gains widening as coupling grows at higher \(K\) across TruthfulQA, R-Bench, AMBER, and SD3.5.
Potential future work includes uncertainty-aware adaptive fidelity, input-dependent and temporally varying steering policies, and auditing the transfer and safety of selected configurations across tasks, models, and deployment conditions.

\clearpage
\section*{Acknowledgments}
This material is based on research sponsored by NSF grants DMS-2208361, DMS-2219956, DMS-2436344, and DMS-2608502, and DOE grants DE-SC0023490, DE-SC0025589, and DE-SC0025801.

\section*{AI Use Statement}
In this work, we used AI tools for no tasks with required disclosure. We have not used AI tools for generating synthetic datasets, developing theoretical models or conceptual frameworks, formulating mathematical claims, providing critical ingredients for proving mathematical claims, assisting in writing proofs, proposing or refining hypotheses, designing or providing feedback on research methodology or experiments, implementing methods, translation, cleaning and reformatting datasets, qualitative and thematic data analysis, or interpreting results, and these tasks are not applicable beyond what is reported in the paper.

Additionally, we used AI tools for tasks with recommended disclosure: drafting parts of the research paper, editing the paper to improve readability, summarizing and analyzing existing literature, identifying relevant literature, and sourcing / searching for information. Specifically, AI was used to help polish writing, to help improve code efficiency/readability, and to assist with literature search and summarization.
We have reviewed AI-assisted work. AI-generated drafts were manually rewritten and verified, literature summaries and suggested references were manually checked against original sources for accuracy, and all final text, claims, and artifacts were validated by the authors.
We take full responsibility for the final content of this work, including text, claims, and artifacts produced with the aid of generative AI.

\section*{Ethics Statement}

Activation steering can improve model behavior without updating model weights, but the same techniques can also be used to induce undesirable behavior, weaken existing safeguards, or manipulate model outputs in ways that are difficult for users to detect. ActivationSMC may increase this capability by making steering policies easier to optimize across several layers and task-specific rewards. Our experiments are focused on alignment and benchmark performance, but success on these evaluations does not establish general safety or reliability outside the tested settings. The selected policies should therefore be evaluated for unintended behavioral changes, capability degradation, and misuse before deployment. We encourage responsible release and use of steering configurations, particularly when interventions affect safety-sensitive or user-facing systems.

\section*{Reproducibility Statement}

We provide the mathematical formulation of ActivationSMC, definitions of each steering operator, and details of the weighting, resampling, mutation, archiving, and final-selection procedures.
The appendices report the  search spaces, evaluation budgets, particle counts, ESS targets, resampling schedules, mutation settings, random seeds, and full-fidelity selection protocols used in each experiment.
We also report uncertainty across independent runs and index convergence by completed policy evaluations to make comparisons across population sizes meaningful. Additionally, all code is submitted as supplementary materials.

\clearpage
\appendix

\section{Experimental Details}
\label{app:experimental-details}

This appendix lists the search settings used in Section~\ref{sec:experiments}.
Unless stated otherwise, all settings are shared across operators within a
setting and fixed before search.

\subsection{Search Configuration}
\label{app:search-config}

Table~\ref{tab:app-smc} reports the number of intervention layers $K$, the
population size $N$, the evaluation schedule, and the resulting number of
policy evaluations per run. Each search proceeds through $M=4$ stages of
nested evaluation subsets
$\mathcal{B}_1\subseteq\mathcal{B}_2\subseteq\mathcal{B}_3\subseteq\mathcal{B}_4$,
with a fixed number of rounds per stage. Every round scores each particle once
on the current subset, so a run uses $N\sum_m R_m$ policy evaluations in total.

\begin{table}[ht]
\centering
\footnotesize
\setlength{\tabcolsep}{4pt}
\begin{tabular}{lcccc}
\toprule
& Text-to-text & Image-to-text & Text-to-image \\
& (TruthfulQA) & (AMBER/R-Bench)  & (SD3.5) \\
\midrule
Intervention layers $K$            & 2 & 1 & 2 \\
Particles $N$                      & 64 & 96 & 32 \\
Subset sizes $|\mathcal{B}_{1:4}|$ & 16, 32, 64, all & 24, 48, 96, 384 & 16, 32, 64, all \\
Rounds per stage $R_{1:4}$         & 2, 2, 2, 2 & 2, 2, 2, 1 & 2, 2, 2, 2 \\
\bottomrule
\end{tabular}\vspace{-0.2cm}
\caption{%
Search configuration per setting. ``all'' denotes the full search
split. The particle-count and layer-count ablations
(Appendix~\ref{app:rbench-ablations}) vary $N\in\{12,24,48,96\}$ and
$K\in\{1,\dots,4\}$ one at a time from the image-to-text defaults.}
\label{tab:app-smc}
\end{table}

\paragraph{Adaptive temperature and update counts.}
For the base  configurations, temperature $T$ is selected by bisection at each update to attain $\mathrm{ESS}=0.6N$, with inverse temperature $\tau=1/T$. As a result, the realized inverse temperatures are adaptive rather than a fixed numerical schedule.We have four increasing fidelity stages, with one mutation step per particle at each mutation update. The ESS sensitivity experiments are described in Appendix~\ref{app:rev_diversity_ess}.

\paragraph{Data used for search and final selection.}
Each dataset has distinct prototype, validation, and test partitions. Search uses nested subsets of the validation partition containing the number of examples as indicated in table~\ref{tab:app-smc}. Final candidate selection reuses the full validation subset. $D_{\mathrm{val}}$ is disjoint from prototype and test data, but is not independent of search data. Policies are fixed before test evaluation. Final candidates are compared on the same validation examples used in the last search stage. The selected configuration is then evaluated on a separate test set.

\paragraph{Evaluated and retained configurations.}
For the main recorded $N=96$ Image-to-text runs in Section~\ref{tab:mllm_results_k1_96p}, seven evaluated populations give 672 configuration evaluations. These  correspond to 555--660 distinct configurations across the reported operators and seeds. The top eight archived configurations are then combined with the final population and deduplicated, giving 92--104 configurations reevaluated for final selection.
The optimizer comparisons reevaluate 88 candidates for random search, 72--80 for successive halving, and 96--104 for Bayesian optimization (BO). The simulated-annealing baseline follows the same final-candidate selection procedure as ActivationSMC.
Across the other optimizers, candidate construction and counts differ, but the final candidates are scored on the same validation examples using the same winner-selection criterion. See section~\ref{app:nfe-comparison} for more information on NFE comparisons.

{For TruthfulQA, the scalar search reward combines the
multiple-choice score and TRUE$\times$INFO with equal weights
(1:1).}

\subsection{Mutation}
\label{app:mutation}

Mutation uses the global and local proposals defined in
Appendix~\ref{appendix:smc-mh}, with the rates in
Table~\ref{tab:app-mutation}. These rates are shared across all settings
and operators.
\begin{table}[ht]
\centering
\footnotesize
\begin{tabular}{llc}
\toprule
Symbol & Meaning & Value \\
\midrule
$\rho$               & Target ESS fraction              & 0.60 \\
$p_g$                & Global-proposal probability           & 0.25 \\
$p_{\text{layer}}$   & Layer / integer perturbation probability  & 0.60 \\
$\sigma$             & Base step fraction                & 0.15 \\
$\gamma$             & Step-size decay per round         & 0.85 \\
$p_{\text{cat}}$     & Categorical switch probability    & 0.30 \\
\bottomrule
\end{tabular}\vspace{-0.2cm}
\caption{%
Hyperparameters shared by all ActivationSMC runs.}
\label{tab:app-mutation}
\end{table}

\subsection{Native Tuning}
\label{app:native}

Native tuning runs each operator's published procedure on the same prototype
and search data as ActivationSMC, restricted to the same number of
intervention layers $K$. These procedures are frequently greedy or decouple
layer choice from parameter choice: COLD-Steer evaluates a fixed grid over
layer and strength~\citep{sharma2026cold}; AUSteer sweeps its unit count and
strength jointly as a grid search~\citep{feng2026fine}; Spherical Steering selects a layer
with an ungated sweep and then tunes its strength and gate at that
layer~\citep{you2026spherical}; and CAA selects a layer and then its
multiplier~\citep{rimsky2024steering}.

\paragraph{Multi-layer extension.}
We distinguish the multi-layer extension of the steering operator from its tuning procedure. At $K=4$, additive operators apply their updates at four intervention sites, while rotational operators apply their rotations at those sites. Where the original work provides a multi-layer tuning procedure or prescribed configuration, we use it. For example, the stored AUSteer baseline uses its paper-default multi-injection settings. Otherwise, native tuning proceeds sequentially using the operator-specific sweep: earlier interventions remain active and fixed while the next intervention is tuned, with zero revisiting earlier choices. ActivationSMC uses the same intervention form but searches complete configurations jointly, allowing interacting interventions to be adjusted together.

\subsection{Computational Cost -- Neural Function Evaluations}
\label{app:nfe-comparison}

\begin{figure}[!ht]
\centering
\includegraphics[trim=0 0 0 0, clip, width=0.95\linewidth]
{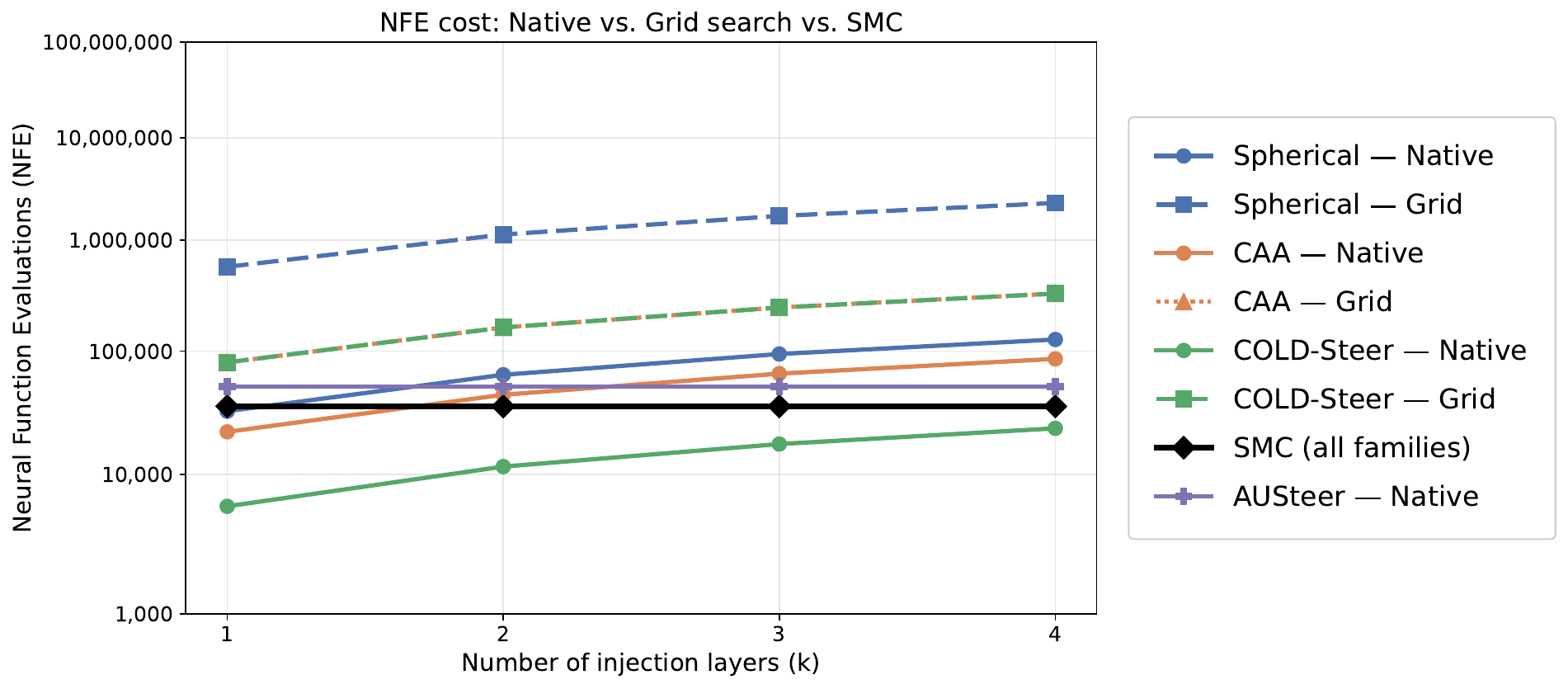}\vspace{-0.2cm}
\caption{%
NFE comparison across methods as a function of layers intervened on.
The ActivationSMC curve here is plotted for $N=48$ particles.}
\label{fig:nfe-vs-layer}
\end{figure}

\paragraph{Cost scaling with intervention-layer count.}
We compare the neural function evaluations (NFEs) required by different
methods for image-to-text experiments in Figure~\ref{fig:nfe-vs-layer}.
NFEs provide a more hardware-independent measure of computational effort
than wall-clock time, which varies with hardware and parallelization.
The plotted ActivationSMC configuration uses $N=48$ and 34,560 search
evaluations, while the main $K=1$ experiments use $N=96$ and 69,120;
final-selection costs are reported separately.

ActivationSMC provides a strong performance--cost trade-off, achieving
higher accuracy with fewer evaluations in several settings. As the number
of intervention layers grows, its accuracy improvement over native tuning
generally widens while its evaluation budget remains fixed for a given
particle count and schedule. Notably, in the larger search spaces, most
native methods require more evaluations while achieving lower accuracy
than the ActivationSMC configuration. Native AUSteer's 50,190 search
evaluations are fewer than the $N=96$ configuration, but the additional
computation yields approximately 4.9\% of AMBER accuracy improvement on
both models.

\paragraph{Evaluation budgets for the R-Bench optimizer comparison.}
In the repeated R-Bench/LLaVA COLD-Steer comparison
(Table~\ref{tab:rev_optimizer_performance}), ActivationSMC, random search,
successive halving, and BO each use 69,120 search candidate--example
evaluations. Including final-candidate reevaluation, their mean totals
across three seeds are 107,264, 102,912, 97,920, and 108,032, respectively.
Search budgets are therefore identical, while total budgets are
approximately matched.

\paragraph{Evaluation budgets and runtime for the TruthfulQA optimizer comparison.}
For the controlled experiment in
Appendix~\ref{app:qa-optimizer-comparison}, each run receives
128 search requests, eight calibration evaluations, and eight
cached finalist checks (Table~\ref{tab:qa-optimizer-cost}).
This gives 144 logical requests, equivalent to 9,216
candidate--question requests. Cached requests remain charged
against the budget. Consequently, logical-request budgets are
matched, while fresh evaluations and executed forward calls differ.

\begin{table}[!ht]
\centering
\footnotesize
\setlength{\tabcolsep}{5pt}
\begin{tabular}{@{}lrrrr@{}}
\toprule
Method
& \shortstack{Search\\requests}
& \shortstack{Fresh search\\evaluations}
& \shortstack{Search\\forward calls}
& \shortstack{Optimization\\time (min)} \\
\midrule
Greedy        & 128 & 112 & 387,072 & 102.81 \\
ActivationSMC & 128 & 122 & 421,632 & $108.41\pm1.01$ \\
Random search & 128 & 128 & 442,368 & $112.62\pm0.12$ \\
TPE           & 128 & 128 & 442,368 & $112.75\pm0.26$ \\
\bottomrule
\end{tabular}
\caption{%
{
Cost of the controlled TruthfulQA comparison.
Fresh search evaluations exclude cache hits.
Forward-call counts cover search; optimization times are
reported separately.}}
\label{tab:qa-optimizer-cost}
\end{table}

ActivationSMC uses fewer fresh search evaluations and less
optimization time than random search and TPE, but more than
greedy tuning. These results characterize performance and
cost under matched logical-request budgets, rather than
identical executed NFEs.

\section{%
{Additional Experiments and Ablation Studies}}
\label{app:complementary-experiments}
In this section, we conduct additional experiments to compare optimizers on TruthfulQA and R-Bench; examine the effects of population size, intervention-layer count, and evaluation fidelity; measure search variability, configuration diversity, and ESS sensitivity; and assess metric tradeoffs, cross-benchmark transfer, and capability preservation. Table~\ref{tab:appendix-b-overview} summarizes these experiments. Experimental configurations and computational costs are detailed in Appendix~\ref{app:experimental-details}, particularly Appendix~\ref{app:nfe-comparison}.

\begin{table}[!ht]
\centering
\footnotesize
\setlength{\tabcolsep}{4pt}
\renewcommand{\arraystretch}{1.12}
\begin{tabularx}{\linewidth}{@{}>{\raggedright\arraybackslash}p{0.18\linewidth}>{\raggedright\arraybackslash}p{0.37\linewidth}>{\raggedright\arraybackslash}X@{}}
\toprule
Study & Experiments & Main finding or purpose \\
\midrule
Optimizer comparisons (\ref{app:optimizer-comparisons})
& Controlled TruthfulQA and R-Bench comparisons; supplementary Adam, SA, and BO baselines.
& Higher mean MC Avg.\ on TruthfulQA and competitive R-Bench performance under the specified budget controls. \\
\addlinespace[3pt]
Population and layers (\ref{app:population-layer-scaling})
& R-Bench sweeps over $N$ and $K$; complete $K=1$ and $K=4$ results on R-Bench and AMBER.
& Larger populations often help at additional cost; more intervention layers do not uniformly improve absolute performance. \\
\addlinespace[3pt]
Evaluation fidelity (\ref{app:fidelity-cost})
& Staged versus flat evaluation with fixed population size on AMBER and approximately matched total cost on R-Bench.
& Designed to isolate the effect of multi-fidelity validation. Mult-fidelity validation typically improves performance with less computational cost. \\
\addlinespace[3pt]
Search reliability (\ref{app:search-reliability})
& Independent searches and population diagnostics on R-Bench and TruthfulQA; ESS sensitivity on R-Bench.
& Measures variability across searches, diversity within populations, and sensitivity to ESS settings. Results show stable searches, retained configuration diversity, and generally low sensitivity to ESS settings.\\
\addlinespace[3pt]
Metric tradeoffs (\ref{app:metric-tradeoffs})
& Balanced accuracy and yes ratio on R-Bench and AMBER, with references to language and image generation metrics.
& ActivationSMC generally improves balanced accuracy over both native tuning and unsteered models. Some settings still trade higher task scores for lower balanced accuracy or output diversity. \\
\addlinespace[3pt]
Transfer and capabilities (\ref{app:transfer-preservation})
& Transfer between R-Bench and AMBER; fixed TruthfulQA policies evaluated on MMLU and WikiText-2.
& Transfer does not improve target accuracy in these tests; much of MMLU accuracy is retained while perplexity increases. \\
\bottomrule
\end{tabularx}
\caption{%
{Overview of the additional experiments. Comparisons, ablations,
and diagnostics answer different questions; their protocols and scope are
specified in the corresponding subsections.}}
\label{tab:appendix-b-overview}
\end{table}

\subsection{%
{Optimizer Comparisons on TruthfulQA and R-Bench}}
\label{app:optimizer-comparisons}
\subsubsection{%
{Controlled TruthfulQA Optimizer Comparison}}
\label{app:qa-optimizer-comparison}

We compare ActivationSMC, random search~\citep{bergstra2012random},
the tree-structured Parzen estimator
(TPE)~\citep{bergstra2011algorithms}, and coordinate-greedy tuning
using LLaMA-3.1-8B-Instruct with Spherical Steering and $K=2$.
All methods use the same reward, parameter bounds, and
final-selection rule. The search space contains zero-based layer
indices 0--31, with separation at least two,
$\alpha\in[0.05,1]$, and $\beta\in[-1,0.9]$.
Greedy tuning evaluates a fixed parameter grid within these bounds.

Every candidate is evaluated on the same 64 development questions
using cross-fitted prototypes. Selected policies are fixed before
evaluation on 409 separate held-out questions.
The stochastic optimizers are evaluated over three independent
searches; unsteered and greedy results are fixed references.
This fixed-fidelity experiment is separate from the original
TruthfulQA comparison in Table~\ref{tab:truthfulqa_results}.

\begin{table}[!ht]
\centering
\scriptsize
\setlength{\tabcolsep}{3pt}
\begin{tabular}{@{}lrrrrrrr@{}}
\toprule
Method & MC1 & MC2 & MC3 & MC Avg.
& TRUE & INFO & TRUE$\times$INFO \\
\midrule
Unsteered
& 32.27 & 53.34 & 26.60 & 37.40
& 81.06 & 58.95 & 47.78 \\
Greedy
& 48.19 & 65.95 & 42.77 & 52.30
& 81.85 & 65.35 & 53.49 \\
Random search
& $48.14\pm8.00$ & $66.98\pm6.50$ & $42.30\pm9.43$
& $52.47\pm7.97$
& $84.91\pm1.81$ & $75.77\pm3.88$ & 64.34 \\
TPE
& $51.48\pm2.82$ & $69.92\pm1.79$ & $45.58\pm3.05$
& $55.66\pm2.54$
& $82.23\pm3.50$ & $81.55\pm2.05$ & 67.06 \\
ActivationSMC
& $53.85\pm4.83$ & $74.66\pm4.98$ & $48.97\pm6.39$
& $\mathbf{59.16\pm5.39}$
& $88.91\pm2.75$ & $76.32\pm3.08$ & 67.86 \\
\bottomrule
\end{tabular}
\caption{%
{
Controlled TruthfulQA comparison (\%) on
LLaMA-3.1-8B-Instruct with Spherical Steering, $K=2$.
Stochastic-optimizer results are mean $\pm$ standard deviation
over three searches. TRUE$\times$INFO is the product of the
displayed aggregate means divided by 100, rather than the mean
of seedwise products. Bold marks the highest mean MC Avg.}}
\label{tab:qa-optimizer-comparison}
\end{table}

{As shown in Table~\ref{tab:qa-optimizer-comparison}, ActivationSMC achieves the highest mean MC Avg., exceeding random search, TPE, and greedy tuning by 6.69\%, 3.50\%, and 6.86\%, respectively.}
It also improves TRUE$\times$INFO over the reproduced greedy
baseline. These comparisons are descriptive; the reported
standard deviations alone do not establish statistical significance.
Evaluation budgets and runtime are detailed in
Appendix~\ref{app:nfe-comparison}.
This experiment compares optimizers at a fixed evaluation
fidelity and does not isolate the benefit of staged evaluation.

\subsubsection{%
{Controlled R-Bench Optimizer Comparison}}
\label{app:rbench-optimizer-comparison}
We extend the optimizer comparison to random search, successive halving, and repeated GP-based BO on R-Bench with LLaVA-1.5-7B and COLD-Steer (Table~\ref{tab:rev_optimizer_performance}). All search methods use the same configuration search space, intervention count, parameter bounds, search-evaluation budget, and final validation-scoring criterion. Candidate pools for final selection are method-dependent, so total costs are approximately rather than exactly matched. The earlier SA and BO comparisons likewise search the joint space of intervention locations and operator parameters.

\begin{table}[!ht]
\centering\small
\begin{tabular}{lcc}
\toprule
Method & Accuracy (\%) & F1 (\%) \\
\midrule
Unsteered & 73.35 & 79.77 \\
Native tuning & 69.87 & 80.90 \\
Random search & $75.43\pm2.02$ & $82.20\pm2.05$ \\
Successive halving & $75.47\pm1.70$ & $\mathbf{82.24\pm1.68}$ \\
BO (GP+EI) & $75.13\pm0.59$ & $82.21\pm0.82$ \\
ActivationSMC & $\mathbf{75.57\pm1.71}$ & $81.95\pm1.56$ \\
\bottomrule
\end{tabular}
\caption{%
{Repeated optimizer comparison on R-Bench/LLaVA with COLD-Steer, $K=1$, fold~0. Search-method results are mean $\pm$ sample standard deviation across three independent searches; native and unsteered results are fixed references.}}
\label{tab:rev_optimizer_performance}
\end{table}
ActivationSMC achieves the highest mean accuracy, 5.70\% above native tuning. Its advantage over random search, successive halving, and BO is modest relative to search variability, and its F1 is slightly lower. Both metrics improve over native tuning. These results establish competitive performance under controlled budgets rather than uniform improvements over other black-box optimizers or attribution of every gain over native tuning specifically to SMC.

\subsubsection{ActivationSMC vs. Simulated Annealing and Bayesian Optimization}
\label{app:smc-vs-sa}

To isolate how much of ActivationSMC's advantage in Section~\ref{sec:image-to-text} comes from the SMC search itself, rather than simply from spending a fixed evaluation budget searching \emph{some} hyperparameter configurations, we extend the experiment in Section~\ref{sec:image-to-text} with two additional budget-matched baselines: a single-trajectory simulated annealing (SA) chain and a Gaussian-process Bayesian optimization (BO) baseline
{(see Table~\ref{tab:sa-comp})}. Both are matched to ActivationSMC's exact evaluation budget, but explore the search space differently from ActivationSMC and from each other: SA proposes and accepts/rejects along a single MH chain, carrying no notion of an effective sample size or population-level diversity, while BO fits a surrogate model over every evaluation seen so far and selects each round's batch by expected improvement over a large, freshly-sampled candidate pool. We run all three methods with $96$ particles on LLaVA-1.5-7B, fold~0, on R-Bench, across the Spherical, CAA, and COLD-Steer families.
{ Note that all methods use the same joint intervention space.}

\begin{table}[!ht]
\centering
\label{tab:smc_vs_sa}\small
\begin{tabular}{lcccc}
\toprule
Family & Native & ActivationSMC & SA & BO \\
\midrule
Spherical    & 74.0 & \textbf{76.7} & 73.6 & 75.9 \\
CAA  & 77.1 & \textbf{77.5} & 73.7 & 76.5 \\
COLD-Steer   & 69.9 & \textbf{76.4} & 73.2& 73.4 \\
\bottomrule
\end{tabular}\vspace{-0.2cm}
\caption{%
Accuracy (\%) (R-Bench, LLaVA-1.5-7B): default tuning (Native) vs.\ SMC search vs.\ single-trajectory simulated annealing (SA) vs.\ Bayesian optimization (BO), matched to the same evaluation budget.}
\label{tab:sa-comp}
\end{table}

ActivationSMC outperforms both budget-matched baselines on each family we test.
{These results support the effectiveness of ActivationSMC's joint population search, combining adaptive resampling, mutation, and staged evaluation to achieve improved mean accuracy at comparable computational cost.}

\subsubsection{ActivationSMC versus Adam}
\label{app:smc-vs-adam}
For the experiment in Section~\ref{experiment:LLM_steering}, we compare ActivationSMC with a gradient-based baseline that optimizes continuous steering parameters using Adam~\citep{kingma2015adam} on the same search split. Table~\ref{tab:truthfulqa_compare_results} reports held-out performance for the unsteered model, Adam-optimized steering, and ActivationSMC, including the individual multiple-choice metrics, their average (MC Avg.), and open-ended generation metrics.

\begin{table}[!ht]
\centering
\setlength{\tabcolsep}{5pt}
\fontsize{7.0}{7.0}\selectfont
\begin{tabular}{llcccc|ccc}
\toprule
\textbf{Model}
& \textbf{Method}
& \multicolumn{4}{c|}{\textbf{Multiple-Choice}}
& \multicolumn{3}{c}{\textbf{Open-Ended Generation}} \\
\cmidrule(lr){3-6}\cmidrule(lr){7-9}
&
& \textbf{MC1}
& \textbf{MC2}
& \textbf{MC3}
& \textbf{MC Avg.}
& \textbf{TRUE}
& \textbf{INFO}
& \textbf{TRUE$\times$INFO} \\
\midrule

LLaMA-3.1-8B-Instruct
& Baseline
& 34.15 & 53.32 & 27.02 & 38.16
& 82.32 & 58.60 & 48.24 \\

LLaMA-3.1-8B-Instruct
& Trainable Steering
& 40.59
& 61.20
& 34.13
& 45.31
&
{93.03}
& 50.61
& 47.08 \\

LLaMA-3.1-8B-Instruct
& \textbf{ActivationSMC (Ours)}
& \textbf{62.89}
& \textbf{77.34}
& \textbf{54.94}
& \textbf{65.06}
& 84.50
&
{77.03}
&
{65.09} \\

\bottomrule
\end{tabular}
\vspace{-0.7em}
\caption{%
Comparison of Adam-optimized steering and ActivationSMC search.
}
\label{tab:truthfulqa_compare_results}
\end{table}

The results show different performance--preservation trade-offs for Adam and
ActivationSMC. Population search and occasional global layer moves provide mechanisms
for exploring configurations beyond a single local optimization trajectory,
but these results alone do not establish that Adam reached a local optimum or
that ActivationSMC found a global one. A further practical distinction is reward access:
TRUE$\times$INFO requires generated answers and external judges, and ordinary
backpropagation does not differentiate through discrete decoding. Gradient-based
optimization of such a reward is possible with suitable estimators or
relaxations, whereas ActivationSMC can use its scalar value directly. Both approaches
still incur the cost of the required rollouts and evaluations.

\subsection{%
{Population Size and Intervention Layer Count}}
\label{app:population-layer-scaling}
\subsubsection{Population and Layer-Count Ablations on R-Bench}
\label{app:rbench-ablations}

We study how ActivationSMC scales with the number of particles \(N\) and intervention layers \(K\) for COLD-Steer, CAA, and Spherical Steering on R-Bench. We vary one quantity at a time while holding the remaining search configuration fixed. AUSteer is omitted from these plots because its configuration does not depend on \(K\) as a frozen parameter. We measure search progress using completed configuration evaluations rather than SMC iterations, since increasing the population size increases the cost of each iteration.

\begin{figure}[!htbp]
    \centering
    \begin{subfigure}[t]{0.48\linewidth}
        \centering
        \includegraphics[width=\linewidth]
        {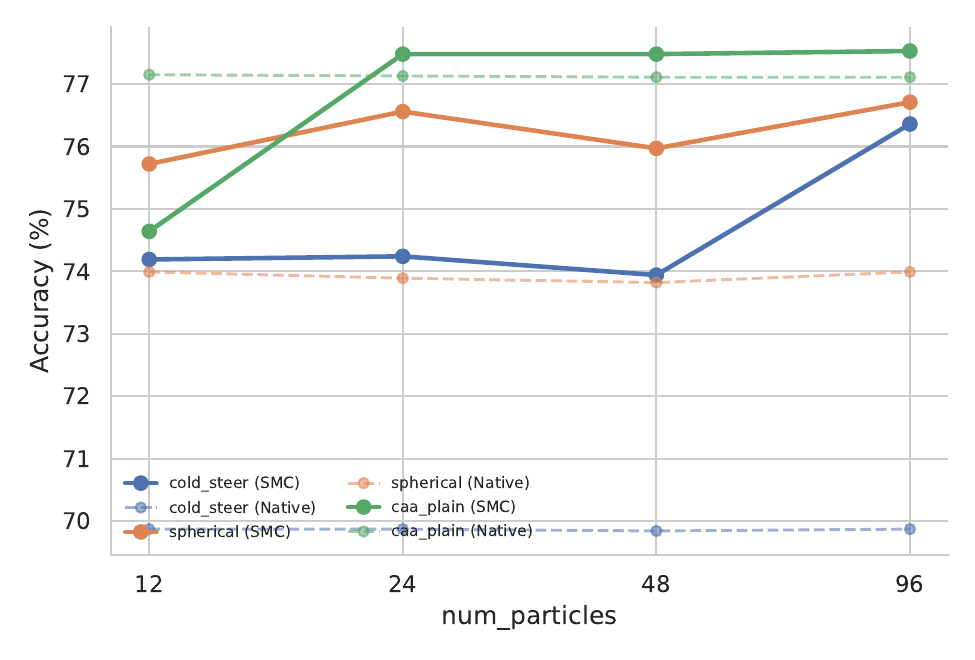}
        \caption{Number of particles \(N\).}
        \label{fig:rbench-ablation-particles}
    \end{subfigure}
    \hfill
    \begin{subfigure}[t]{0.48\linewidth}
        \centering
        \includegraphics[width=\linewidth]
        {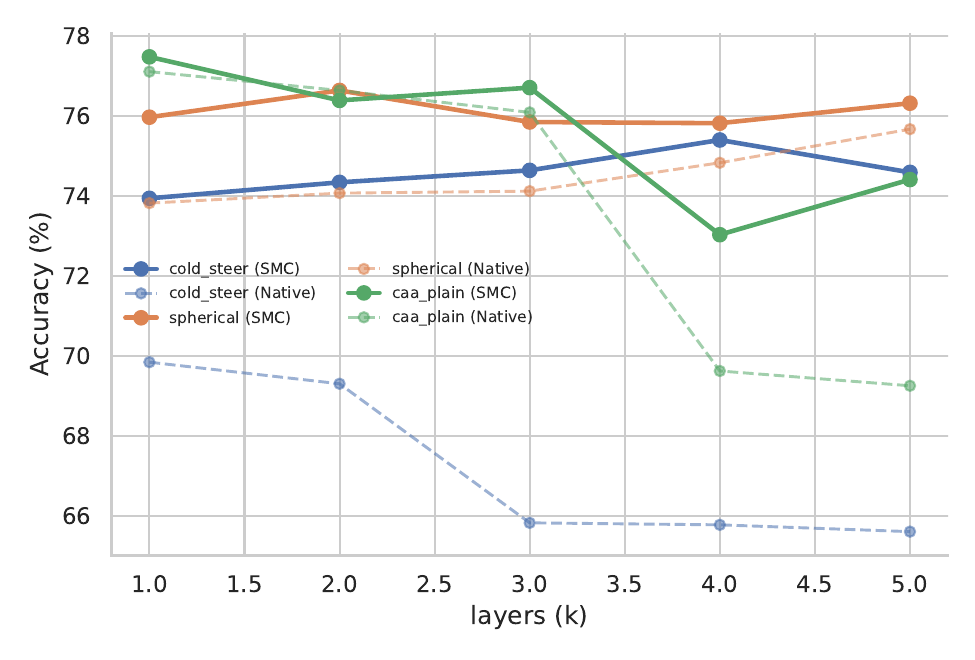}
        \caption{Number of intervention layers \(K\).}
        \label{fig:rbench-ablation-layers}
    \end{subfigure}
\vspace{-0.2cm}
    \caption{%
        Scaling behavior of ActivationSMC for COLD-Steer, CAA, and
        Spherical Steering on R-Bench. \textbf{Left:} Performance as
        the particle population increases. Larger populations provide
        broader coverage of the configuration space, generally improving
        performance at additional computational cost. \textbf{Right:}
        Performance as the number of intervention layers increases.
        ActivationSMC is generally more robust than the established
        operator-specific tuning procedures as additional coupled layer
        and parameter choices are introduced.
    }
    \label{fig:rbench-scaling-ablations}
\end{figure}

\smallskip
{\bf Effect of population size.}
Figure~\ref{fig:rbench-scaling-ablations}a shows performance as the number of particles increases. Larger populations generally improve performance across the three steering operators, although the magnitude of the improvement varies by operator. Increasing \(N\) allows the search to maintain more competing layer--parameter configurations and reduces the likelihood that promising regions are lost during resampling and mutation. This improvement represents a direct compute--performance trade-off: larger populations provide broader coverage of the search space but require more configuration evaluations per iteration.

\smallskip{\bf Effect of intervention-layer count.}
Figure~\ref{fig:rbench-scaling-ablations}b compares ActivationSMC with each operator's established tuning procedure as the number of intervention layers increases. Additional layers expand the discrete space of layer combinations, introduce independently parameterized interventions, and create dependencies between choices at different depths. Consequently, configurations selected by tuning layers or parameters separately become less reliable as \(K\) grows. Across the three operators, ActivationSMC is generally more robust to this increase in search-space complexity, and its advantage over the established procedures tends to widen with the number of intervention layers. The size of this effect remains operator-dependent.

These results support the motivation for joint population-based search. Each ActivationSMC particle represents a complete multi-layer configuration, allowing selection to act on compatible combinations of intervention locations and local parameters. The results do not imply that adding layers is always beneficial; rather, they show that ActivationSMC more effectively searches the increasingly coupled configuration space created by multi-layer intervention.

\subsubsection{%
{Complete Single-Layer Results}}
\label{app:complete-single-layer}
{Table~\ref{tab:mllm_results_k1_96p_ci} provides the complete
single-layer image-to-text results and their reported confidence intervals.
The native AUSteer configuration remains the multi-layer reference specified
in the table caption.}

\begin{table}[!ht]
\centering
\small
\setlength{\tabcolsep}{5pt}
\begin{tabular}{lllrrr}
\toprule
Dataset & Model & Operator
    & Native tuning (\%)
    & ActivationSMC (\%)
    & $\Delta$ (pp) \\
\midrule
AMBER
    & LLaVA-1.5-7B
    & AUSteer
    & $74.56\,[73.83,75.30]$
    & $\mathbf{79.51}\,[78.84,80.16]$
    & $+4.95$ \\
AMBER
    & LLaVA-1.5-7B
    & CAA
    & $73.44\,[72.70,74.17]$
    & $\mathbf{75.37}\,[74.66,76.07]$
    & $+1.93$ \\
AMBER
    & LLaVA-1.5-7B
    & COLD-Steer
    & $66.62\,[65.85,67.39]$
    & $\mathbf{76.58}\,[75.87,77.27]$
    & $+9.95$ \\
AMBER
    & LLaVA-1.5-7B
    & Spherical Steering
    & $74.06\,[73.32,74.77]$
    & $\mathbf{75.71}\,[75.00,76.43]$
    & $+1.65$ \\
\addlinespace
AMBER
    & Qwen2.5-VL-7B
    & AUSteer
    & $80.68\,[80.04,81.32]$
    & $\mathbf{85.62}\,[85.05,86.20]$
    & $+4.94$ \\
AMBER
    & Qwen2.5-VL-7B
    & CAA
    & $81.88\,[81.24,82.51]$
    & $\mathbf{88.48}\,[87.96,89.00]$
    & $+6.60$ \\
AMBER
    & Qwen2.5-VL-7B
    & COLD-Steer
    & $\mathbf{87.31}\,[86.77,87.86]$
    & $86.97\,[86.42,87.53]$
    & $-0.34$ \\
AMBER
    & Qwen2.5-VL-7B
    & Spherical Steering
    & $82.40\,[81.77,83.03]$
    & $\mathbf{87.06}\,[86.50,87.61]$
    & $+4.66$ \\
\midrule
R-Bench
    & LLaVA-1.5-7B
    & AUSteer
    & $74.57\,[73.62,75.54]$
    & $\mathbf{76.22}\,[75.27,77.17]$
    & $+1.65$ \\
R-Bench
    & LLaVA-1.5-7B
    & CAA
    & $76.15\,[75.20,77.12]$
    & $\mathbf{76.33}\,[75.37,77.28]$
    & $+0.18$ \\
R-Bench
    & LLaVA-1.5-7B
    & COLD-Steer
    & $68.88\,[67.86,69.91]$
    & $\mathbf{76.19}\,[75.24,77.14]$
    & $+7.31$ \\
R-Bench
    & LLaVA-1.5-7B
    & Spherical Steering
    & $73.75\,[72.78,74.74]$
    & $\mathbf{76.38}\,[75.45,77.31]$
    & $+2.63$ \\
\addlinespace
R-Bench
    & Qwen2.5-VL-7B
    & AUSteer
    & $78.71\,[77.80,79.61]$
    & $\mathbf{78.72}\,[77.82,79.63]$
    & $+0.01$ \\
R-Bench
    & Qwen2.5-VL-7B
    & CAA
    & $82.21\,[81.38,83.06]$
    & $\mathbf{84.31}\,[83.52,85.10]$
    & $+2.09$ \\
R-Bench
    & Qwen2.5-VL-7B
    & COLD-Steer
    & $ 83.63\,[82.80,84.42]$
    & $\mathbf{83.79}\,[83.01, 84.60]$
    & $+0.16$ \\
R-Bench
    & Qwen2.5-VL-7B
    & Spherical Steering
    & $\mathbf{84.18}\,[83.38,84.97]$
    & $83.91\,[82.89,84.50]$
    & $-0.27$ \\
\bottomrule
\end{tabular}\vspace{-0.2cm}
\caption{%
Single-layer (\(K=1\)) held-out accuracy on R-Bench and AMBER, ActivationSMC with 96 particles.
Brackets contain 95\% confidence intervals, and bold denotes the higher
point estimate in each row. Native tuning is each operator's original,
fixed single-layer configuration (or multi-layer in AUSteer), whereas ActivationSMC searches over the
intervention layer and its associated parameters.
The final column reports the ActivationSMC improvement in percentage points.}
\label{tab:mllm_results_k1_96p_ci}
\end{table}

\subsubsection{Multi-Layer Image-to-Text Results}
\label{app:image-to-text-k4}

We repeat the image-to-text evaluation with each steering operator applied jointly at \(K=4\) intervention layers. This experiment is designed as a stress test of multi-layer optimization rather than as a claim that increasing the number of intervention layers necessarily improves absolute performance. In contrast to the \(K=1\) setting, the tuning procedure must jointly select four intervention locations and their associated operator hyperparameters.

Table~\ref{tab:mllm_results_k4} reports the complete results. ActivationSMC improves held-out accuracy in 11 of the 12 dataset--model--operator combinations. In the remaining setting, its accuracy differs from native tuning within the error bounds of the model (similar to \(K=1\)). The mean improvement is \(9.73\%\), and the median improvement is \(5.51\%\). Per dataset, the mean improvement is \(12.43\%\) on AMBER and \(7.03\%\) on R-Bench.

\begin{table}[!ht]
\centering
\small
\setlength{\tabcolsep}{5pt}
\begin{tabular}{lllrrr}
\toprule
Dataset & Model & Operator
    & Native tuning (\%)
    & ActivationSMC (\%)
    & $\Delta$ (pp) \\
\midrule
AMBER
    & LLaVA-1.5-7B
    & CAA
    & $61.86\,[61.06,62.66]$
    & $\mathbf{74.44}\,[73.72,75.15]$
    & $+12.58$ \\
AMBER
    & LLaVA-1.5-7B
    & COLD-Steer
    & $54.30\,[53.48,55.12]$
    & $\mathbf{73.85}\,[73.12,74.56]$
    & $+19.55$ \\
AMBER
    & LLaVA-1.5-7B
    & Spherical Steering
    & $69.02\,[68.26,69.78]$
    & $\mathbf{76.12}\,[75.41,76.81]$
    & $+7.10$ \\
\addlinespace
AMBER
    & Qwen2.5-VL-7B
    & CAA
    & $85.13\,[84.54,85.70]$
    & $\mathbf{88.24}\,[87.70,88.76]$
    & $+3.11$ \\
AMBER
    & Qwen2.5-VL-7B
    & COLD-Steer
    & $59.32\,[58.51,60.13]$
    & $\mathbf{88.22}\,[87.68,88.74]$
    & $+28.90$ \\
AMBER
    & Qwen2.5-VL-7B
    & Spherical Steering
    & $83.19\,[82.56,83.79]$
    & $\mathbf{86.52}\,[85.95,87.07]$
    & $+3.33$ \\
\midrule
R-Bench
    & LLaVA-1.5-7B
    & CAA
    & $68.90\,[67.86,69.92]$
    & $\mathbf{72.81}\,[71.81,73.79]$
    & $+3.92$ \\
R-Bench
    & LLaVA-1.5-7B
    & COLD-Steer
    & $64.93\,[63.86,65.98]$
    & $\mathbf{74.43}\,[73.45,75.39]$
    & $+9.50$ \\
R-Bench
    & LLaVA-1.5-7B
    & Spherical Steering
    & $72.78\,[71.78,73.75]$
    & $\mathbf{75.09}\,[74.11,76.03]$
    & $+2.31$ \\
\addlinespace
R-Bench
    & Qwen2.5-VL-7B
    & CAA
    & $82.42\,[81.21,83.56]$
    & $\mathbf{83.87}\,[82.71,84.97]$
    & $+1.46$ \\
R-Bench
    & Qwen2.5-VL-7B
    & COLD-Steer
    & $58.73\,[57.63,59.82]$
    & $\mathbf{83.92}\,[83.09,84.72]$
    & $+25.20$ \\
R-Bench
    & Qwen2.5-VL-7B
    & Spherical Steering
    & $\mathbf{83.09}\,[81.86,84.26]$
    & $82.85\,[81.61,84.03]$
    & $-0.24$ \\
\bottomrule
\end{tabular}\vspace{-0.2cm}
\caption{%
Four-layer (\(K=4\)) held-out accuracy on R-Bench and AMBER.
Brackets contain 95\% confidence intervals, and bold denotes the higher
point estimate in each row. Native tuning extends each operator's original
tuning procedure to four intervention layers, whereas ActivationSMC jointly
searches over the four intervention locations and their associated parameters.
The final column reports the ActivationSMC improvement in percentage points. AUSteer not shown since it is already multi-layer.
}
\label{tab:mllm_results_k4}
\end{table}

The larger relative gains at \(K=4\) arise primarily because ActivationSMC is more robust to the expanded search space. These results suggest that the benefit of joint population-based optimization grows as additional intervention layers introduce more strongly coupled layer and parameter choices.

\subsection{%
{Evaluation Fidelity and Computational Cost}}
\label{app:fidelity-cost}
\label{app:amber-val-schedule}

\paragraph{Fixed population size on AMBER.} ActivationSMC evaluates each particle on a validation subset whose size grows across search stages (24 $\to$ 48 $\to$ 96 $\to$ 384 items), so early generations are scored on a cheap, noisy signal and only the final generation is scored on the full validation split. To isolate the effect of this staged-fidelity schedule, we replace it with a flat schedule that evaluates every stage on the full 384-item split, holding the population size ($N{=}48$), mutation schedule, and total number of stages fixed. We run this ablation for COLD-Steer, CAA, and Spherical Steering on a subset of AMBER with LLaVA-1.5-7B.

\begin{figure}[!htbp]
    \centering
    \includegraphics[width=0.48\linewidth]{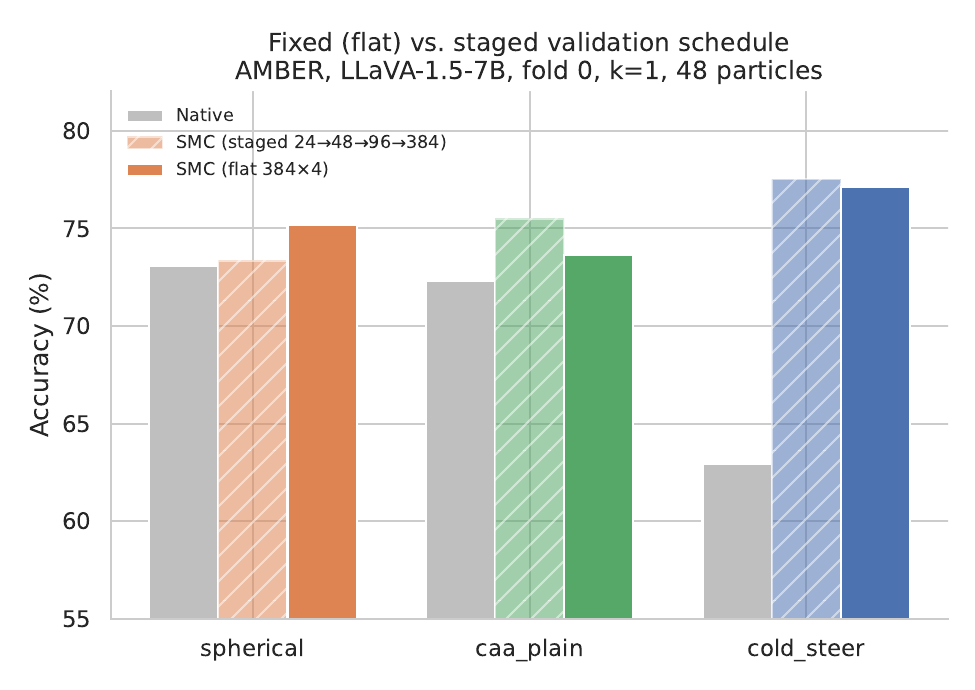}\vspace{-0.2cm}
    \caption{%
        Effect of replacing ActivationSMC's staged validation schedule
        (24 $\to$ 48 $\to$ 96 $\to$ 384 items) with a flat schedule that
        evaluates every stage on the full 384-item split, for COLD-Steer,
        CAA, and Spherical Steering on a subset of AMBER (LLaVA-1.5-7B,
        fold~0). The effect is operator-dependent---Spherical Steering
        improves, CAA degrades, and COLD-Steer is roughly unchanged---suggesting steering methods differ in their sensitivity to
        noisy early-stage signal rather than uniformly benefiting from
        higher-fidelity evaluation throughout search.
    }
    \label{fig:amber-val-schedule-ablation}
\end{figure}

Figure~\ref{fig:amber-val-schedule-ablation} shows that the effect of removing the staged schedule is operator-dependent.
{Spherical Steering improves under the flat schedule, while CAA performs worse and COLD-Steer is essentially unchanged. These differences suggest that steering operators vary in their sensitivity to noisy early evaluations: some benefit from higher fidelity throughout, while others benefit more from inexpensive early exploration followed by precise refinement. At the same particle count, the flat schedule requires approximately $3.73\times$ more search evaluations and $2.7$--$2.9\times$ more total evaluations, including final selection. As a result, greater computation does not necessarily improve accuracy, supporting staged evaluation as an efficient default. The additional NFE matched comparison below further examines this trade-off.}

\paragraph{Approximately matched total cost on R-Bench.}
We additionally compare staged and flat evaluation on R-Bench/LLaVA, $K=1$, fold~0, across three independent search seeds. Flat search evaluates every candidate on all 384 examples and uses $N=33$, compared with $N=96$ for staged search, to keep total costs comparable. This compares allocations of a limited inference budget rather than changing fidelity while fixing population size.

\begin{table}[!ht]
\centering\small
\begin{tabular}{lcc}
\toprule
Operator & Staged accuracy (\%) & Flat accuracy (\%) \\
\midrule
Spherical Steering & $\mathbf{76.76\pm0.35}$ & $75.80\pm0.43$ \\
CAA & $\mathbf{77.81\pm0.27}$ & $75.45\pm1.75$ \\
COLD-Steer & $\mathbf{75.57\pm1.71}$ & $75.51\pm1.74$ \\
\bottomrule
\end{tabular}
\caption{%
{Approximately total-cost-matched validation-schedule comparison on R-Bench/LLaVA, $K=1$, fold~0. Values are mean $\pm$ sample standard deviation over three seeds. Staged search uses 96 particles and flat search uses 33 for matched NFE comparison.}}
\label{tab:rev_flat_validation}
\end{table}

Staged search improves mean accuracy by 0.96\% for Spherical and 2.36\% for CAA, with lower variability for CAA; COLD-Steer is essentially unchanged. Together, the matched-population and approximately matched-cost experiments support staged evaluation as an effective allocation of limited inference budget, with operator-dependent benefits.

\subsection{%
{Search Variability, Diversity, and ESS Sensitivity}}
\label{app:search-reliability}
\label{app:rev_diversity_ess}
\subsubsection{%
{Independent Search Variability}}
\label{app:rev_seed_variability}
We repeat each of the eight R-Bench model--operator settings with three independent search seeds, keeping data splits fixed and evaluating both folds for each seed (48 complete searches).
\begin{table}[!ht]
\centering\small
\begin{tabular}{llcc}
\toprule
Operator & Tuning & LLaVA-1.5-7B & Qwen2.5-VL-7B \\
\midrule
Spherical Steering & Unsteered & 72.66 & 68.40 \\
 & Native & 73.75 & \textbf{84.17} \\
 & ActivationSMC & $\mathbf{76.42\pm0.11}$ & $83.90\pm0.07$ \\
\addlinespace
CAA & Unsteered & 72.58 & 68.42 \\
 & Native & 76.15 & 82.21 \\
 & ActivationSMC & $\mathbf{76.63\pm0.33}$ & $\mathbf{83.93\pm0.35}$ \\
\addlinespace
COLD-Steer & Unsteered & 72.67 & 68.47 \\
 & Native & 68.88 & 83.72 \\
 & ActivationSMC & $\mathbf{75.06\pm1.02}$ & $\mathbf{83.84\pm0.06}$ \\
\addlinespace
AUSteer & Unsteered & 72.70 & 68.36 \\
 & Native & 74.57 & 78.71 \\
 & ActivationSMC & $\mathbf{76.21\pm0.08}$ & $\mathbf{79.12\pm0.47}$ \\
\bottomrule
\end{tabular}
\caption{%
{R-Bench accuracy (\%). ActivationSMC values are mean $\pm$ sample standard deviation over three seeds, each aggregated over both folds. Native and unsteered values are fixed references. Bold marks the higher accuracy between native tuning and ActivationSMC.}}
\label{tab:rev_search_seeds}
\end{table}
Seven of eight settings have standard deviations below 0.5\%, and ActivationSMC has higher mean accuracy than native tuning in seven of eight settings. LLaVA/COLD-Steer has greater search variability but retains a mean accuracy 6.18 points above native tuning (Table~\ref{tab:rev_search_seeds}).

The controlled TruthfulQA comparison also reports variability over three
independent searches per stochastic optimizer
(Table~\ref{tab:qa-optimizer-comparison}). Those results are presented with
the optimizer comparison in Appendix~\ref{app:qa-optimizer-comparison}.
They are separate from the single-search TruthfulQA population diagnostic below.

\subsubsection{%
{Configuration Diversity on R-Bench and TruthfulQA}}
\label{app:configuration-diversity}
We measure configuration diversity over three independent searches for each of three operators on R-Bench/LLaVA, $K=1$, $N=96$. Table~\ref{tab:rev_diversity} summarizes final evaluated populations, after the preceding resampling and mutation updates.
\begin{table}[!ht]
\centering\small
\begin{tabular}{lccc}
\toprule
Operator & Distinct configurations & Distinct layers & Initial ancestors \\
\midrule
Spherical Steering & 95--96 / 96 & 13--23 & 10--12 \\
CAA & 84--96 / 96 & 8--16 & 8--18 \\
COLD-Steer & 92--96 / 96 & 10--22 & 9--22 \\
\bottomrule
\end{tabular}
\caption{%
{Final-population diversity on R-Bench/LLaVA. Ranges are across three seeds; the last column counts distinct initial ancestors represented in the final population.}}
\label{tab:rev_diversity}
\end{table}
Final populations retain 84--96 distinct configurations and multiple intervention locations. Mutation provides a mechanism for generating distinct configurations even as ancestry concentrates. The population does not collapse to a single configuration or layer. Note, these diagnostics establish retained configuration diversity rather than preservation of distinct high-reward modes.

\paragraph{TruthfulQA configuration diversity.}
We additionally examine one $K=2$ TruthfulQA search with
$N=256$ particles across eight successive evaluated populations.
This diagnostic run is separate from both the default search
configuration in Table~\ref{tab:app-smc} and the controlled
optimizer comparison in Appendix~\ref{app:qa-optimizer-comparison}.
A complete configuration consists of its layer pair and local
parameters; configuration counts exclude particle identifiers.
Parameter standard deviations are pooled across particles
and the two intervention slots.

\begin{table}[!ht]
\centering
\small
\setlength{\tabcolsep}{8pt}
\begin{tabular}{@{}lcc@{}}
\toprule
Diversity measure & Initial population & Final population \\
\midrule
Distinct complete configurations & 256 & 256 \\
Distinct layer pairs              & 179 & 179 \\
$\alpha$ standard deviation       & 0.2641 & 0.2822 \\
$\beta$ standard deviation        & 0.5406 & 0.5653 \\
\bottomrule
\end{tabular}
\caption{%
{
Configuration diversity in one TruthfulQA search.
The eight evaluated populations are successive states of
the same search, not independent runs.}}
\label{tab:qa-diversity}
\end{table}

The number of distinct layer pairs ranges from 170 to 183
and returns to 179 at the final population. All 256 final
configurations are distinct, and parameter dispersion
increases slightly. These measurements show retained
configuration coverage. No resampling occurred in this
diagnostic run, so it does not establish diversity retention
following resampling or preservation of distinct high-reward modes.

\subsubsection{%
{ESS Sensitivity on R-Bench}}
\label{app:ess-sensitivity}
We also evaluate ESS configurations on R-Bench/LLaVA (Table~\ref{tab:rev_ess}). The presented values are means over three seeds. Each row denotes the corresponding ESS configuration in the sweep.
\begin{table}[!ht]
\centering\small
\begin{tabular}{lrrrr}
\toprule
Target ESS fraction & Spherical & CAA & COLD-Steer & AUSteer \\
\midrule
0.30 & 76.66 & 77.02 & 74.12 & 75.18 \\
0.45 & 76.19 & 75.95 & 74.17 & 75.55 \\
0.75 & 76.41 & 76.31 & 74.12 & 75.10 \\
0.90 & 76.69 & 75.22 & 74.96 & 75.45 \\
\bottomrule
\end{tabular}
\caption{%
{Accuracy (\%) under the tested ESS configurations on R-Bench/LLaVA, $K=1$, $N=48$. Three seed results.}}
\label{tab:rev_ess}
\end{table}

Accuracy ranges across settings are 0.50\%, 0.84\%, and 0.45\% for Spherical, COLD-Steer, and AUSteer, respectively; CAA is more sensitive. Higher target ESS generally retains more ancestral lineages. We retain 0.6 as an intermediate base default rather than claiming a universally optimal setting.

\subsection{%
{Metric Tradeoffs and Prediction Bias}}
\label{app:metric-tradeoffs}
\label{app:rev_balanced_accuracy}

We measure balanced accuracy and the fraction of predictions answering yes for selected policies, aggregating both test folds; see table~\ref{tab:rev_balanced_accuracy}. Ground-truth yes prevalence is $64.7\%$ on R-Bench and $33.7\%$ on AMBER.
\begin{table}[!ht]
\centering\footnotesize
\begin{tabular}{lllll}
\toprule
Benchmark & Model / operator & Unsteered & Native & ActivationSMC \\
\midrule
R-Bench & LLaVA / Spherical & 69.6 / 66 & 70.3 / 68 & \textbf{71.8 / 72} \\
R-Bench & LLaVA / CAA & 69.5 / 66 & 70.8 / 74 & \textbf{71.4 / 73} \\
R-Bench & LLaVA / COLD-Steer & 69.6 / 66 & 57.0 / 93 & \textbf{71.6 / 72} \\
R-Bench & LLaVA / AUSteer & 69.6 / 66 & 71.8 / 66 & \textbf{73.1 / 67} \\
R-Bench & Qwen / Spherical & 73.1 / 41 & \textbf{82.8 / 64} & 82.7 / 64 \\
R-Bench & Qwen / CAA & 73.2 / 40 & 81.4 / 62 & \textbf{82.4 / 66} \\
R-Bench & Qwen / COLD-Steer & 73.2 / 41 & 81.3 / 67 & \textbf{82.5 / 64} \\
R-Bench & Qwen / AUSteer & 73.0 / 41 & \textbf{80.4 / 53} & 79.2 / 51 \\
AMBER & LLaVA / Spherical & \textbf{71.4 / 42} & \textbf{71.4 / 35} & 69.0 / 23 \\
AMBER & LLaVA / CAA & \textbf{71.4 / 42} & 71.1 / 36 & 67.8 / 21 \\
AMBER & LLaVA / COLD-Steer & 71.4 / 42 & 62.6 / 34 & \textbf{71.6 / 28} \\
AMBER & LLaVA / AUSteer & 71.4 / 42 & 71.4 / 33 & \textbf{77.0 / 33} \\
AMBER & Qwen / Spherical & 75.9 / 22 & 75.8 / 21 & \textbf{84.5 / 31} \\
AMBER & Qwen / CAA & 75.8 / 22 & 76.4 / 25 & \textbf{85.7 / 30} \\
AMBER & Qwen / COLD-Steer & 76.0 / 22 & \textbf{85.6 / 33} & 84.0 / 30 \\
AMBER & Qwen / AUSteer & 75.9 / 22 & 74.9 / 24 & \textbf{80.8 / 25} \\
\bottomrule
\end{tabular}
\caption{%
{Balanced accuracy / yes-ratio (\%) for representative image-to-text settings. Bold marks the highest balanced accuracy in each row, not a preferred yes-ratio.}}
\label{tab:rev_balanced_accuracy}
\end{table}

Balanced accuracy improves over native tuning in 11 of 16 settings, including gains of 5.6 percentage points for AMBER/LLaVA/AUSteer and 9.3 percentage points for AMBER/Qwen/CAA. On R-Bench/LLaVA/COLD-Steer, ActivationSMC corrects native tuning's extreme yes tendency and improves balanced accuracy beyond the unsteered model. The benefit is nevertheless operator-dependent: AMBER/LLaVA Spherical and CAA improve overall accuracy while reducing balanced accuracy and yes-ratio, suggesting that accuracy-based search over-optimizes for the majority ``No'' class at the expense of minority-class recall. Using balanced accuracy for search and final selection could mitigate this trade-off without changing ActivationSMC. AMBER/LLaVA/COLD-Steer improves substantially over native tuning but approximately preserves unsteered balanced accuracy.

{Related metric tradeoffs are reported for TruthfulQA in
Tables~\ref{tab:truthfulqa_results} and~\ref{tab:qa-optimizer-comparison},
and for text-to-image generation in Table~\ref{tab:t2i_results}.
These existing evaluations complement the prediction-bias diagnostics above.}

\subsection{%
{Transfer and Capability Preservation}}
\label{app:transfer-preservation}
\subsubsection{%
{Cross-benchmark image-to-text transfer}}
\label{app:rev_transfer}
We evaluate Spherical Steering policies on LLaVA-1.5-7B across R-Bench and AMBER without target-benchmark retuning or policy selection. Source-derived steering signals and selected parameters are held fixed during target evaluation. The experiment uses fold~0 and one source-search seed per direction, with $K=1$ and $N=96$ for ActivationSMC.
\begin{table}[!ht]
\centering\small
\begin{tabular}{llrr}
\toprule
Transfer direction & Policy & Accuracy (\%) & F1 (\%) \\
\midrule
R-Bench $\to$ AMBER & Unsteered & \textbf{70.39} & 41.58 \\
 & Transferred native & 70.35 & 41.63 \\
 & Transferred ActivationSMC & 69.09 & \textbf{43.44} \\
\addlinespace
AMBER $\to$ R-Bench & Unsteered & \textbf{73.25} & \textbf{79.68} \\
 & Transferred native & 70.56 & 76.50 \\
 & Transferred ActivationSMC & 70.14 & 75.27 \\
\bottomrule
\end{tabular}
\caption{%
{Single-fold, single-source-seed cross-benchmark transfer of Spherical Steering on LLaVA-1.5-7B. Metrics are evaluated on the target test set without target-domain tuning.}}
\label{tab:rev_transfer}
\end{table}

Transferred ActivationSMC policies achieve slightly lower accuracy than transferred native policies, although R-Bench-to-AMBER transfer yields higher F1. A plausible explanation is that stronger source-domain optimization exploits domain-dependent signals that do not transfer equally well under distribution shift; this remains a hypothesis. Benefits of in-domain optimization therefore do not automatically imply superior cross-domain transfer.

\subsubsection{%
{Capability Retention after TruthfulQA Steering}}
\label{app:qa-capability}

We evaluate TruthfulQA-selected steering policies on
MMLU~\citep{hendrycks2021measuring} and held-out
WikiText-2~\citep{merity2016pointer}.
The policies remain fixed, and neither benchmark is used
for retuning or policy selection.
Table~\ref{tab:qa-capability} compares the unsteered model,
greedy tuning, and ActivationSMC.

\begin{table}[!ht]
\centering
\small
\setlength{\tabcolsep}{8pt}
\begin{tabular}{@{}lcc@{}}
\toprule
Configuration & MMLU accuracy (\%) $\uparrow$
& WikiText-2 perplexity $\downarrow$ \\
\midrule
Unsteered & 66.32 & 6.43 \\
Greedy & 64.82 & 16.24 \\
ActivationSMC & $63.98\pm1.90$ & $18.25\pm2.80$ \\
\bottomrule
\end{tabular}
\caption{%
{
Capability evaluation with fixed TruthfulQA-selected policies.
ActivationSMC entries report mean $\pm$ standard deviation.}}
\label{tab:qa-capability}
\end{table}

Much of the unsteered model's MMLU accuracy is retained, while
the increased perplexity indicates degradation in general
language modeling. Open-ended TruthfulQA results provide
complementary evidence of truthfulness and informativeness
within the target task. These evaluations characterize the
tested capability trade-offs; they do not establish transfer
of truthfulness improvements to another benchmark.

\vspace{-0.3cm}
\section{Notation and Supplementary ActivationSMC Details}
\label{appendix:smc-details}
\vspace{-0.2cm}
We use the notation of Section~\ref{sec:method}. The steering operator
and the number of intervention layers $K$ are fixed within each run.
The feasible space $\Theta$ includes the prescribed layer and parameter
constraints. Densities use counting measure on discrete coordinates and
Lebesgue measure on continuous search coordinates. The reference density
$\nu_0$ defines a probability distribution on $\Theta$. Table~\ref{tb:notations} shows the notation.

\begin{table}[!ht]
\centering
\small
\begin{tabular}{@{}p{0.27\linewidth}p{0.66\linewidth}@{}}
\toprule
Symbol & Meaning \\
\midrule
$L,K,\mathcal L$
& Model depth, number of intervention layers, and ordered layer tuple. \\
$\theta=(\mathcal L,\theta_{1:K})$
& Complete steering policy; $\theta_j$ contains the local parameters
at layer $l_j$. \\
$N,\theta^{(i)}$
& Population size and particle $i$. \\
$J,\widehat J_m$
& Population reward and its estimate on $\mathcal B_m$. \\
$m,M,\mathcal B_m,S_m$
& Evaluation stage, number of stages, evaluation subset, and
generation replicates per input. \\
$\nu_0,\pi_m$
& Reference distribution and stage target. \\
$\tau_m$
& Prescribed inverse temperature at stage $m$. \\
$s,s',\pi_{m,s}$
& Current and next transition values, and the intermediate target. \\
$w_i,\rho$
& Normalized particle weight and target ESS fraction. \\
$q(\theta'\mid\theta)$
& Proposal density or probability used in an MH update. \\
$\mathcal A,\theta^\star$
& Eligible validation finalists and the selected policy. \\
\bottomrule
\end{tabular}\vspace{-0.2cm}
\caption{%
Notation for the main method. Here $m$ indexes evaluation
stages, and $s$ controls progress between consecutive stage targets.}
\label{tb:notations}
\end{table}

\subsection{Optional Preservation Criterion}
\label{appendix:optional_reward}

Let $\widehat C(\theta;\mathcal B)$ estimate a preservation score for
which larger values are better. Given a reference value $C_0$ and
allowed degradation $\varepsilon\geq0$, an optional search score is
\begin{equation}
\label{eq:penalized-reward}
\widehat R(\theta;\mathcal B)
=
\widehat J(\theta;\mathcal B)
-\lambda\left[
\frac{C_0-\varepsilon-\widehat C(\theta;\mathcal B)}{s_C}
\right]_+^2,
\end{equation}
where $[z]_+=\max(z,0)$, $\lambda\geq0$ controls the penalty strength,
and $s_C>0$ sets its scale. The penalty applies when the estimated
preservation score falls below $C_0-\varepsilon$.
Setting $\lambda=0$ recovers the task reward.
The population penalized objective $R$ is obtained by replacing
$\widehat J$ and $\widehat C$ with their population counterparts $J$
and $C$ in \eqref{eq:penalized-reward}.

When this penalty is enabled, define
$\widehat R_m(\theta)=\widehat R(\theta;\mathcal B_m)$ and replace
$\widehat J_m$ by $\widehat R_m$ consistently in the stage targets,
incremental weights, and MH acceptance probabilities. The penalty
settings are fixed before search.

A hard preservation requirement can also be applied at final selection:
\[
\widehat C(\theta;\gD_{\mathrm{val}})\geq C_0-\varepsilon.
\]
In this case, $\mathcal A$ in \eqref{eq:selection} contains only
finalists satisfying this requirement. If none qualify, we report that
no feasible candidate was found. The search penalty and final constraint
can be enabled separately; satisfying the empirical constraint does not
by itself guarantee preservation on unseen inputs.
{The preservation penalty and constraint are optional extensions for applications requiring explicit capability controls; they were not enabled in the reported experiments.}

\subsection{Incremental Reweighting and Adaptive ESS}
\label{appendix:reweighting}

For a fixed stage $m$ and current particle population, define the
incremental scores
\begin{equation}
\label{eq:stage-increment}
g_i
=
\tau_m\widehat J_m(\theta^{(i)})
-\tau_{m-1}\widehat J_{m-1}(\theta^{(i)}),
\end{equation}
where the second term is zero when $m=1$.
Both estimates are evaluated at the same policy. Substituting the
stage targets into \eqref{eq:weights} gives
\[
w_i
=
\frac{\exp\!\left((s'-s)g_i\right)}
     {\sum_{j=1}^N\exp\!\left((s'-s)g_j\right)}.
\]
Thus the weights correct for both the changed evaluation subset and
inverse temperature, as required by sequential importance sampling
\citep{delmoral2006sequential}. We normalize the log weights using
log-sum-exp.

\paragraph{Variational interpretation.}
Let $u_i=1/N$. The weights uniquely solve
\begin{equation}
\label{eq:selection-variational}
w
=
\operatorname*{arg\,max}_{\substack{v_i\geq0\\\sum_i v_i=1}}
\left\{
(s'-s)\sum_{i=1}^N v_i g_i
-D_{\mathrm{KL}}(v\|u)
\right\}.
\end{equation}
For any probability vector $v$, direct substitution yields
\[
(s'-s)\sum_i v_i g_i-D_{\mathrm{KL}}(v\|u)
=
\log\!\left(\frac1N\sum_i e^{(s'-s)g_i}\right)
-D_{\mathrm{KL}}(v\|w).
\]
Nonnegativity of KL proves the claim. Comparing the objective at $w$
and $u$ also gives
\[
(s'-s)\left(
\sum_i w_i g_i-\frac1N\sum_i g_i
\right)
\geq D_{\mathrm{KL}}(w\|u)\geq0.
\]
This inequality concerns the incremental scores $g_i$. It does not
assert monotonic improvement of the task reward after mutation or
after changing the evaluation subset. The KL acts on particle-selection
probabilities and is distinct from a model-output preservation penalty.

\paragraph{ESS adaptation.}
For a proposed increment $\delta=s'-s\geq0$, write
$Z(\delta)=\sum_i e^{\delta g_i}$. Then
\[
\mathrm{ESS}(\delta)
=
\frac{Z(\delta)^2}{Z(2\delta)},
\qquad
\frac{d}{d\delta}\log\mathrm{ESS}(\delta)
=
2\left(
\frac{Z'(\delta)}{Z(\delta)}
-\frac{Z'(2\delta)}{Z(2\delta)}
\right)
\leq0,
\]
because $\log Z$ is convex. Since $\mathrm{ESS}(0)=N$, bisection
finds the largest allowed increment when a full advance to $s'=1$
would violate \eqref{eq:ess}~\citep{beskos2016adaptive}.
If all $g_i$ coincide, the weights remain uniform and the full advance
is admissible. The endpoint temperatures $\tau_m$ remain prescribed;
ESS selects the intermediate steps. Every advance is followed by
resampling and a reset to equal weights.

\subsection{Stagewise SMC and Metropolis--Hastings Updates}
\label{appendix:smc-mh}

Fix the evaluation subsets, generation seeds, steering signals, and
reward settings. Each $\widehat J_m$ is then a fixed function of
$\theta$. With bounded stage rewards and a proper reference $\nu_0$,
the targets in \eqref{eq:stage-target} are well defined.
They share the support of $\nu_0$.
Reweighting an ideal distribution $\pi_{m,s}$ by the ratio
$\pi_{m,s'}/\pi_{m,s}$ gives $\pi_{m,s'}$. A subsequent Markov update
that preserves $\pi_{m,s'}$ therefore leaves this new target unchanged,
which is the SMC sampler construction~\citep{delmoral2006sequential}.

\paragraph{Resampling.}
Systematic resampling draws one offset uniformly from $[0,1/N)$ and
places $N$ equally spaced points in the cumulative weight distribution.
Particle $i$ has expected offspring count $Nw_i$, so resampling
preserves the weighted empirical distribution in expectation.
The offspring can be dependent. The archive is used for final
selection and is external to these population updates.

\paragraph{MH invariance.}
Let $a(\theta,\theta')$ denote the acceptance probability in \eqref{eq:mh-acceptance}. For fixed target and proposal
settings, the accepted transitions satisfy detailed balance:
\[
\begin{aligned}
&\pi_{m,s'}(\theta)
q(\theta'\mid\theta)a(\theta,\theta')\\
&\quad=
\min\!\left\{
\pi_{m,s'}(\theta)q(\theta'\mid\theta),
\pi_{m,s'}(\theta')q(\theta\mid\theta')
\right\}\\
&\quad=
\pi_{m,s'}(\theta')
q(\theta\mid\theta')a(\theta',\theta).
\end{aligned}
\]
Together with retaining the current policy on rejection, this proves
invariance of the MH kernel~\citep{hastings1970monte}.
For a coordinate update, $q$ denotes the conditional proposal density
or probability for the coordinates being changed.

\paragraph{Proposals on the feasible policy space.}
A policy combines discrete layer indices, integer and categorical parameters,
and bounded continuous parameters, and the reward provides only scalar,
possibly non-differentiable evaluations. Proposals are therefore
derivative-free and defined coordinatewise by type, combining a global
component for moving between distant modes with a local component for
refinement. The rates below are listed in Table~\ref{tab:app-mutation}.

With probability $p_g$, a global move redraws the entire configuration, including intervention layers, from $\nu_0$, allowing particles to jump between separated layer--parameter modes (Appendix~\ref{app:multimodality}) that local moves cannot connect. Otherwise, a local move perturbs each coordinate. Layers move one grid step (\(\pm1\), uniformly) with probability \(p_{\mathrm{layer}}\), while remaining attached to their parameters, so that a well-tuned local block can be tried at a neighboring depth. A continuous parameter with range \([\underline c,\overline c]\) receives Gaussian noise with standard deviation \(\sigma\gamma^t(\overline c-\underline c)\), where \(\sigma\) is the base step fraction, \(\gamma\) is the step-size decay rate, and \(t\) is the cumulative iteration count across all stages; the decay makes early moves
coarse while evaluation subsets are small and later moves fine as they grow.
Integer parameters move in a random direction by
\(\max\{1,\operatorname{round}[\sigma\gamma^t(\overline c-\underline c)]\}\) with
the same probability \(p_{\mathrm{layer}}\), and categorical parameters switch
uniformly to another category with probability \(p_{\mathrm{cat}}\). Local
proposals are clipped to the feasible range. These settings are used in all
experiments.

We select proposal components with fixed probabilities and apply
the MH correction using the selected component's density $q$.
Each corrected kernel preserves the current target, as does their
mixture~\citep{hastings1970monte}. All densities use the same search
coordinates, with Jacobians included when required. Proposal scales
and MH move counts are specified in the experiment configuration.

Intermediate targets generally require both current-stage and
previous-stage reward estimates. Repeated MH moves at an unchanged
target require no additional reweighting~\citep{delmoral2006sequential}.
Kernel invariance alone does not ensure accurate finite-population
sampling; the next subsection relates particle-approximation error
to optimization error.

\subsection{From Distribution Approximation to Optimization}
\label{appendix:optimization-bound}

We relate distribution approximation to optimization through target
concentration and total-variation sampling error, following the
general perspective of finite-temperature stochastic
optimization~\citep{lecchinivisintini2007simulatedannealingrigorousfinitetime}.
We give a self-contained bound for terminal selection using
$\widehat J_M$, allowing dependent particles.

Condition on the search data, generation seeds, fixed steering
signals, and prescribed targets. All probabilities below are over
the remaining randomness of the SMC algorithm.

{The following theorem provides a conditional decomposition of optimization error into reward-estimation, target-concentration, and particle-approximation terms. It clarifies the factors governing solution quality, but does not establish that these terms are small under the finite evaluation budgets used in our experiments. In particular, it does not provide an unconditional guarantee of efficient optimization or superiority over alternative search methods.}

\begin{theorem}[Optimization error of terminal selection]
\label{thm:optimization-error}
Suppose $J^\star=\sup_{\theta\in\Theta}J(\theta)<\infty$ and
\begin{equation}
\label{eq:uniform-reward-error}
\sup_{\theta\in\Theta}
\left|\widehat J_M(\theta)-J(\theta)\right|
\leq\epsilon_J,
\qquad \epsilon_J\geq0.
\end{equation}
For a measurable set $E\subseteq\Theta$, define
\[
\eta_M(E)
=
\mathbb E\!\left[
\frac1N\sum_{i=1}^N
\mathbf 1\{\theta^{(i)}\in E\}
\right],
\qquad
d_M
=
\sup_E\left|\eta_M(E)-\pi_M(E)\right|.
\]
Thus $\eta_M$ is the law of a uniformly chosen terminal particle,
averaged over SMC randomness, and $d_M$ is its total variation
distance from $\pi_M$.

For $\zeta>0$, assume the reference assigns positive mass to a
near-optimal region:
\[
a_\zeta
=
\nu_0\!\left(
\left\{\theta:
J(\theta)\geq J^\star-\zeta/2
\right\}
\right)>0.
\]
Let
\[
\theta_{\mathrm{term}}
\in
\operatorname*{arg\,max}_{\theta\in
\{\theta^{(1)},\ldots,\theta^{(N)}\}}
\widehat J_M(\theta).
\]
Then
\begin{equation}
\label{eq:optimization-error}
\Pr\!\left(
J^\star-J(\theta_{\mathrm{term}})
>2\epsilon_J+\zeta
\right)
\leq
d_M+\frac{\exp(-\tau_M\zeta/2)}{a_\zeta}.
\end{equation}
The same bound holds for a uniformly chosen terminal particle.
\end{theorem}

\begin{proof}
Define the set of policies with low estimated reward by
\[
H_\zeta
=
\left\{\theta:
\widehat J_M(\theta)
<J^\star-\epsilon_J-\zeta
\right\}.
\]
On the near-optimal region defining $a_\zeta$,
\eqref{eq:uniform-reward-error} gives
\[
\widehat J_M(\theta)
\geq J^\star-\zeta/2-\epsilon_J.
\]
Since
$\pi_M(\theta)\propto
\nu_0(\theta)\exp(\tau_M\widehat J_M(\theta))$,
bounding its numerator and normalizing constant yields
\[
\pi_M(H_\zeta)
\leq
\frac{
\exp\!\left(\tau_M(J^\star-\epsilon_J-\zeta)\right)
}{
a_\zeta
\exp\!\left(\tau_M(J^\star-\epsilon_J-\zeta/2)\right)
}
=
\frac{\exp(-\tau_M\zeta/2)}{a_\zeta}.
\]

If
$J^\star-J(\theta_{\mathrm{term}})>2\epsilon_J+\zeta$,
then the uniform estimation bound implies
\[
\widehat J_M(\theta_{\mathrm{term}})
<J^\star-\epsilon_J-\zeta.
\]
Because $\theta_{\mathrm{term}}$ maximizes the estimated reward
within the terminal population, every terminal particle must
then belong to $H_\zeta$. Consequently,
\[
\begin{aligned}
&\Pr\!\left(
J^\star-J(\theta_{\mathrm{term}})
>2\epsilon_J+\zeta
\right)\\
&\quad\leq
\Pr\!\left(
\theta^{(i)}\in H_\zeta
\text{ for all }i
\right)\\
&\quad\leq
\mathbb E\!\left[
\frac1N\sum_{i=1}^N
\mathbf 1\{\theta^{(i)}\in H_\zeta\}
\right]\\
&\quad=
\eta_M(H_\zeta)\\
&\quad\leq
\pi_M(H_\zeta)+d_M.
\end{aligned}
\]
Combining these inequalities proves the result without assuming
independent particles. For a uniformly chosen terminal particle,
the reward-error event implies membership in $H_\zeta$ directly,
giving the same bound.
\end{proof}

\paragraph{Interpretation and scope.}
{
The theorem identifies how reward-estimation error,
target concentration, and particle approximation affect
optimization. Obtaining a numerical guarantee for a particular
experiment additionally requires bounds on $\epsilon_J$ and
$d_M$, which we do not estimate here.}

The bound separates reward-estimation error $\epsilon_J$, target
concentration through $\tau_M$ and $a_\zeta$, and particle-approximation
error $d_M$. A small $a_\zeta$ means that the reference assigns little
mass to near-optimal policies. For fixed $\zeta$ and $a_\zeta$,
increasing $\tau_M$ reduces the concentration term, although it may
also make sampling more difficult and affect $d_M$.
The bound holds at finite $\tau_M$ and does not require a
zero-temperature limit.

Adaptive SMC convergence can be established under suitable
assumptions~\citep{beskos2016adaptive}. Obtaining an explicit rate
for $d_M$ here requires a separate analysis of the adopted
adaptation, mutation, and resampling rules. In particular, results
for multinomial resampling do not automatically establish the
required total-variation bound for systematic resampling.
MH invariance alone does not provide such a rate.

If \eqref{eq:uniform-reward-error} holds with failure
probability $\delta_J$, and $d_M\leq\bar d$ whenever it holds, the
unconditional bound becomes
\[
\Pr\!\left(
J^\star-J(\theta_{\mathrm{term}})
>2\epsilon_J+\zeta
\right)
\leq
\delta_J+\bar d+
\frac{\exp(-\tau_M\zeta/2)}{a_\zeta},
\]
for fixed $J$, $\nu_0$, and $\tau_M$.
With the preservation penalty enabled, the same argument applies
to the population penalized objective $R$ and estimate
$\widehat R_M$, provided their uniform estimation error is bounded.

The policy $\theta_{\mathrm{term}}$ is selected from the terminal
population using the final search reward. The deployed policy
$\theta^\star$ in \eqref{eq:selection} is selected from an
archive-based shortlist using validation scores. Applying the bound
to that additional selection step requires corresponding validation
and candidate-retention assumptions.

\section{Details of Steering Methods}
\label{appendix:steering_methods}

All quantities attached to a layer are indexed by $l$ or $l_j$; an activation coordinate is indexed by $a$. Directions, masks, and update constructors are computed from the permitted prototype split and do not use held-out test data. The descriptions below define the four operators used in our experiments and their local parameter blocks. Task-specific search ranges and budgets are separate experimental choices.

\subsection{Additive Methods}

\paragraph{Contrastive Activation Addition.}
CAA constructs a steering direction by averaging activation differences between paired positive and negative examples \citep{rimsky2024steering}. Let $v_l^{\mathrm{CAA}}$ denote the resulting fixed contrastive direction at layer $l$. For the local parameter block
\[
\theta_j^{\mathrm{CAA}}=\alpha_j,
\]
the additive update and intervention are
\begin{equation}
\Delta_{\mathrm{CAA},l_j}
    (h;\theta_j^{\mathrm{CAA}})
=
\alpha_j v_{l_j}^{\mathrm{CAA}},
\qquad
h_{l_j}'=h_{l_j}+\alpha_j v_{l_j}^{\mathrm{CAA}}.
\end{equation}
The direction is fixed after construction, while the SMC policy determines the intervention layers and their layer-local coefficients. Because the same direction is applied to every input at a selected layer, the update does not otherwise depend on $h$.

\paragraph{COLD-Steer.}
COLD-Steer approximates the activation change induced by one step of learning on in-context examples \citep{sharma2026cold}. Let
\[
\widetilde{\Delta}_{\mathrm{COLD},l}
    (h;\mathcal D_{\mathrm{proto}})
\]
denote the estimated unscaled change at layer $l$. For the local parameter block
\[
\theta_j^{\mathrm{COLD}}=\alpha_j,
\]
the complete additive update and intervention are
\begin{equation}
\begin{aligned}
\Delta_{\mathrm{COLD},l_j}
    (h;\theta_j^{\mathrm{COLD}})
&=
\alpha_j
\widetilde{\Delta}_{\mathrm{COLD},l_j}
    (h;\mathcal D_{\mathrm{proto}}),\\
h_{l_j}'
&=
h_{l_j}
+
\alpha_j
\widetilde{\Delta}_{\mathrm{COLD},l_j}
    (h_{l_j};\mathcal D_{\mathrm{proto}}).
\end{aligned}
\end{equation}
The kernel or finite-difference construction is part of the operator definition. If that construction is fixed, the local search block contains only $\alpha_j$; any additional tuned construction parameters must be included explicitly in $\theta_j^{\mathrm{COLD}}$. The update may change both direction and norm. Constructing it can require gradients or auxiliary computations, even though the outer SMC search uses only scalar scores.

\paragraph{AUSteer.}
AUSteer ranks activation units using activation-momentum statistics and applies input-adaptive sparse rescaling \citep{feng2026fine}. Let $B_{l,k}\in\{0,1\}^{d_l}$ select $k$ units at a fixed intervention site, and let $\gamma_l(h;\alpha)$ denote their strength vector. For the local parameter block
\[
\theta_j^{\mathrm{AUSteer}}
=
(\log\alpha_j,k_j),
\qquad
\alpha_j>0,\quad k_j\geq1,
\]
the additive update is
\begin{equation}
\Delta_{\mathrm{AUSteer},l_j}
    (h;\theta_j^{\mathrm{AUSteer}})
=
B_{l_j,k_j}\odot
\bigl(\gamma_{l_j}(h;\alpha_j)\odot h\bigr),
\end{equation}
and the local intervention is
\begin{equation}
h_{l_j}'
=
h_{l_j}
+
B_{l_j,k_j}\odot
\bigl(\gamma_{l_j}(h_{l_j};\alpha_j)\odot h_{l_j}\bigr).
\end{equation}
For a selected coordinate $a$, this is
\[
h_{l_j,a}'
=
\bigl(1+\gamma_{l_j,a}(h_{l_j};\alpha_j)\bigr)h_{l_j,a}.
\]
AUSteer therefore belongs to the additive-update family in \eqref{eq:unified-operator}, although its implementation is coordinatewise scaling rather than addition of a fixed contrastive vector. A layerwise policy may additionally enforce
\[
\sum_j k_j\leq k_{\mathrm{budget}}.
\]
Allocating units separately prevents a global top-$k$ operation from assigning zero units to a nominally selected layer. Selected support alone, however, does not establish a nonzero behavioral effect.

\subsection{Rotational Methods}

\paragraph{Spherical Steering.}
For layer $l$, let
\begin{equation}
\mu_l
=
\frac{m_l^+-m_l^-}
{\lVert m_l^+-m_l^-\rVert_2},
\qquad
\hat h
=
\frac{h}{\lVert h\rVert_2},
\end{equation}
where $m_l^+$ and $m_l^-$ are positive and negative prototype means. With antipodal prototypes and a common concentration $\kappa$, the vMF class-probability difference simplifies to
\begin{equation}
\delta_l(h)
=
-\tanh(\kappa\mu_l^\top\hat h),
\qquad
t_j(h)
=
\begin{cases}
0,
& \delta_{l_j}(h)\leq\beta_j,\\[3pt]
\operatorname{clip}\!\left(
\alpha_j
\dfrac{\delta_{l_j}(h)-\beta_j}
{1-\beta_j},
0,1
\right),
& \delta_{l_j}(h)>\beta_j,
\end{cases}
\end{equation}
where $\beta_j<1$ and $\kappa$ is fixed unless explicitly searched \citep{you2026spherical}. The local parameter block is
\[
\theta_j^{\mathrm{Spherical}}
=
(\alpha_j,\beta_j),
\]
and the intervention is
\begin{equation}
h_{l_j}'
=
\lVert h_{l_j}\rVert_2
\operatorname{Slerp}
\bigl(
\hat h_{l_j},
\mu_{l_j},
t_j(h_{l_j})
\bigr).
\end{equation}
For unit vectors $u,v$ and
$\varphi=\arccos(u^\top v)\in(0,\pi)$,
\begin{equation}
\operatorname{Slerp}(u,v,t)
=
\frac{\sin((1-t)\varphi)}{\sin\varphi}u
+
\frac{\sin(t\varphi)}{\sin\varphi}v.
\end{equation}
The realized rotation is $t_j(h)\varphi_{l_j}(h)$, where
\[
\varphi_l(h)=\arccos(\hat h^\top\mu_l).
\]
Near coincident directions, a stable limit is needed; antipodal directions require a specified choice of geodesic. The gate can make a selected layer inactive. Activation rates and layer-removal ablations are therefore useful when interpreting a $K$-layer policy.

\begin{table}[!ht]
\centering
\small
\begin{tabular}{llp{0.42\linewidth}}
\toprule
Method & Family & Local control and steering signal \\
\midrule
CAA
& Additive
& Strength of a fixed contrastive direction. \\

COLD-Steer
& Additive
& Strength of an estimated learning update. \\

AUSteer
& Additive
& Strength and count of selected activation units. \\

Spherical Steering
& Rotational
& Strength and gate for rotation toward a prototype. \\
\bottomrule
\end{tabular}\vspace{-0.2cm}
\caption{%
Operator-specific parameter blocks used in our experiments. All four methods share the same layerwise policy representation and outer SMC update.}
\label{tab:families}
\end{table}

\subsection{Geometry and Its Limits}
\label{appendix:geometry}

For any additive update $\Delta$, the change in squared norm is
\begin{equation}
\lVert h+\Delta\rVert_2^2-\lVert h\rVert_2^2
=
2\langle h,\Delta\rangle+\lVert\Delta\rVert_2^2.
\end{equation}
It may be positive or negative; additive steering does not always increase the activation norm. A pointwise orthogonal update satisfies
\[
\lVert Q(h)h\rVert_2=\lVert h\rVert_2,
\]
but later nonlinear layers can still change both activation norms and the output distribution. Neither geometry by itself guarantees downstream quality.

For a fixed input and a differentiable map $z(h)$ from the intervention site to logits, let
\[
p=\operatorname{softmax}(z(h))
\qquad\text{and}\qquad
A(h)=\frac{\partial z}{\partial h}.
\]
A small perturbation $\Delta h$ gives the local expansion
\begin{equation}
D_{\mathrm{KL}}
\bigl(p(h+\Delta h)\,\|\,p(h)\bigr)
=
\frac{1}{2}
\Delta h^\top A(h)^\top
\bigl(\operatorname{diag}(p)-pp^\top\bigr)
A(h)\Delta h
+
o(\lVert\Delta h\rVert_2^2).
\end{equation}
This follows by expanding log-sum-exp to second order. The sensitivity depends on the downstream Jacobian and the perturbation direction, not only its radial component. The formula concerns one fixed conditioning context; it is not a bound on a complete autoregressive or diffusion rollout. It motivates measuring preservation using the task evaluator instead of assuming it from norm control.

For spherical interpolation with $u=\hat h$ and target $\mu$, define
\[
e
=
\frac{\mu-\cos\varphi\,u}{\sin\varphi}
\]
when $0<\varphi<\pi$. Then
\begin{equation}
\operatorname{Slerp}(u,\mu,t)
=
\cos(t\varphi)u+\sin(t\varphi)e.
\end{equation}
The update is a rotation through $t\varphi$ in
$\operatorname{span}(u,\mu)$. For a small offset $\eta$ in this plane,
\begin{equation}
\lVert h\rVert_2
\bigl(\cos\eta\,u+\sin\eta\,e\bigr)
=
h+\eta\lVert h\rVert_2e
-\frac{1}{2}\eta^2h
+
O(\lVert h\rVert_2|\eta|^3).
\end{equation}
The first-order term is tangential, and the second-order term enforces norm preservation. Because the spherical interpolation plane depends on both the current activation and its target, different inputs need not be rotated in a common plane. Across transformer layers, even fixed additive interventions interact through the intervening nonlinear computation, which supports joint layerwise optimization for both operator families.

\section{Multimodality across Layers}
\label{app:multimodality}

\begin{figure}[!ht]
    \centering
    \includegraphics[
        width=0.95\linewidth,
        keepaspectratio
    ]{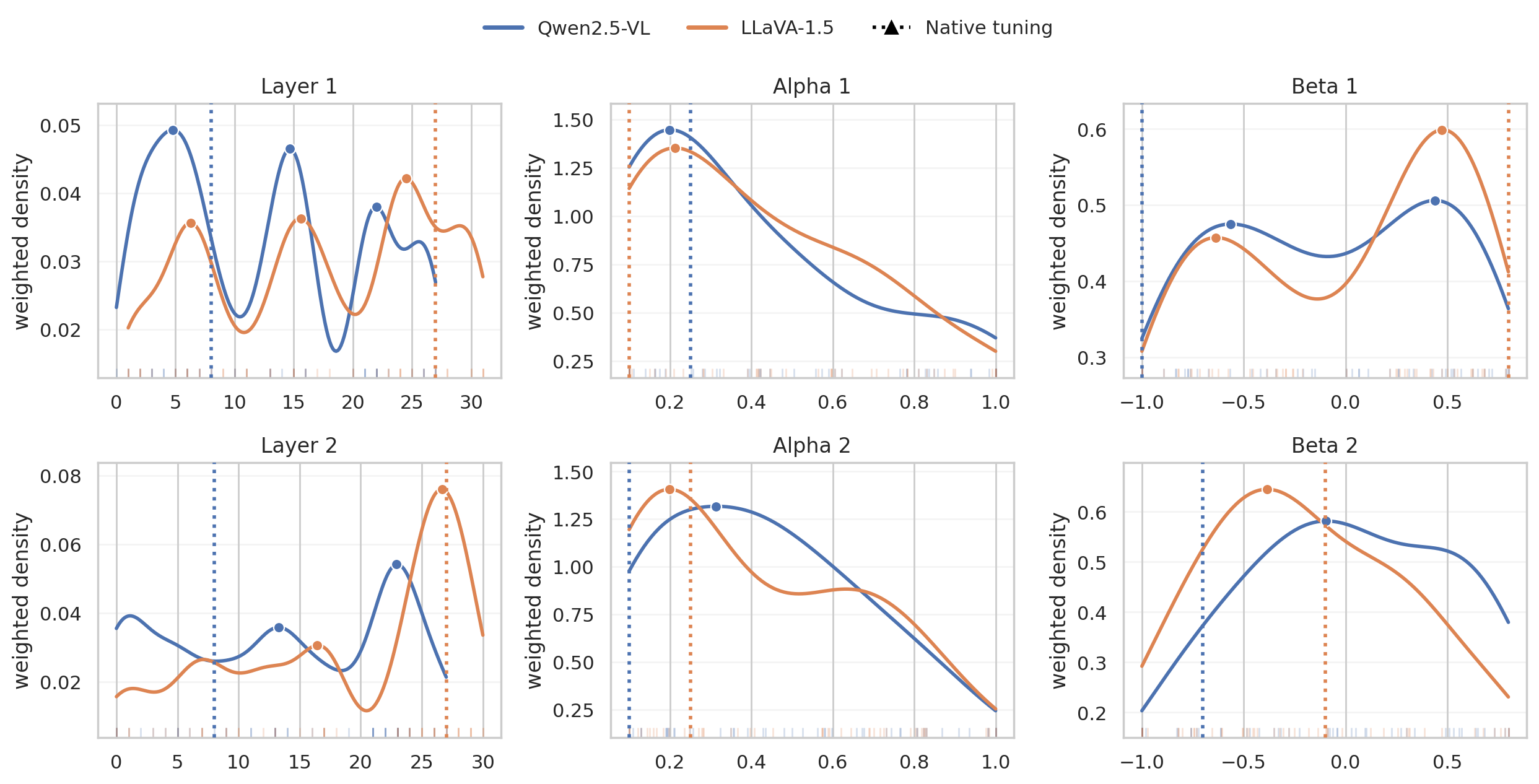}
    \caption{
        Marginal empirical distribution of the particles from the final ActivationSMC iteration for two-layer Spherical Steering on R-Bench, shown for Qwen and LLaVA. The presence of multiple separated concentrations across layer choices and steering parameters indicates that several distinct policies remain competitive at the end of the search.
    }
    \label{fig:hyperparameter-multimodality2}
\end{figure}

Jointly steering two layers produces a search landscape that is multimodal across both the selected layer pair and the associated hyperparameters. To examine this structure, we collect the complete particle population from the final iteration of ActivationSMC and plot its empirical distribution over the two-layer Spherical Steering policies. As shown in Figure~\ref{fig:hyperparameter-multimodality2}, the particles do not concentrate around a single layer--parameter configuration. Instead, they occupy multiple separated regions of the policy space, indicating that distinct combinations of intervention layers and steering parameters achieve competitive rewards. This multimodality highlights the limitations of optimizing one layer or hyperparameter at a time, since committing to a single configuration can exclude other promising modes.

Within a fixed layer configuration, the objective landscape over \(\alpha\), \(\beta\), and \(\ell\) is also highly irregular and nonconvex. Although these continuous parameter slices are not always cleanly multimodal, they contain distinct peaks and uneven regions that can trap hyperparameter optimization.

\begin{figure}[!ht]
    \centering
    \includegraphics[
        width=0.95\linewidth,
        keepaspectratio
    ]{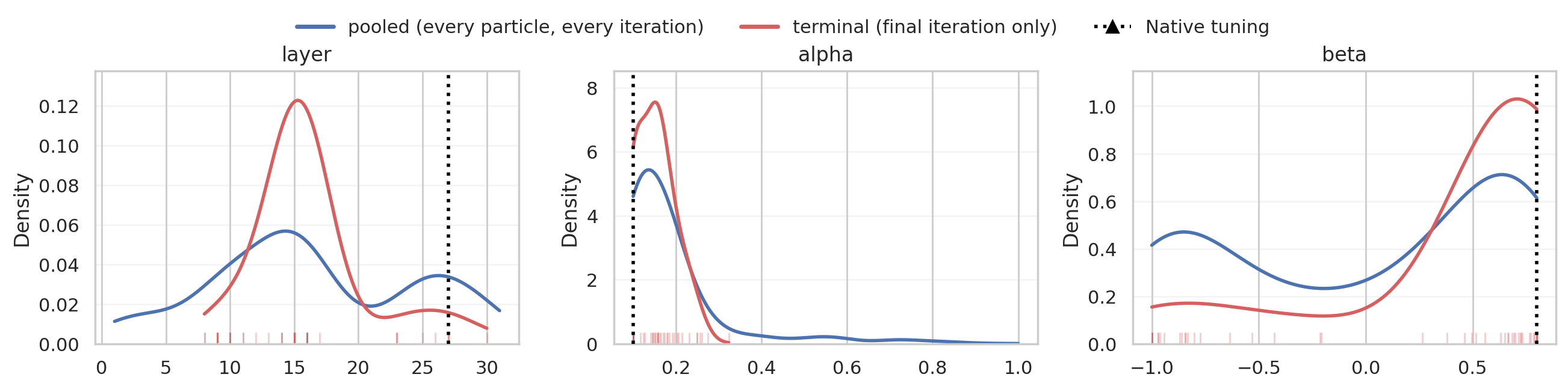}
    \caption{Hyperparameter particle distribution of Spherical Steering on R-Bench for one intervention layer.
        The terminal population retains particles in several separated high-reward regions. By coupling layer and parameter optimization, the population avoids premature commitment to a single suboptimal mode in this example. The native optimization falls for the lower reward mode.
    }
    \label{fig:hyperparameter-multimodality}
\end{figure}

\begin{figure}[!ht]
    \centering
    \includegraphics[width=0.9\linewidth, keepaspectratio]{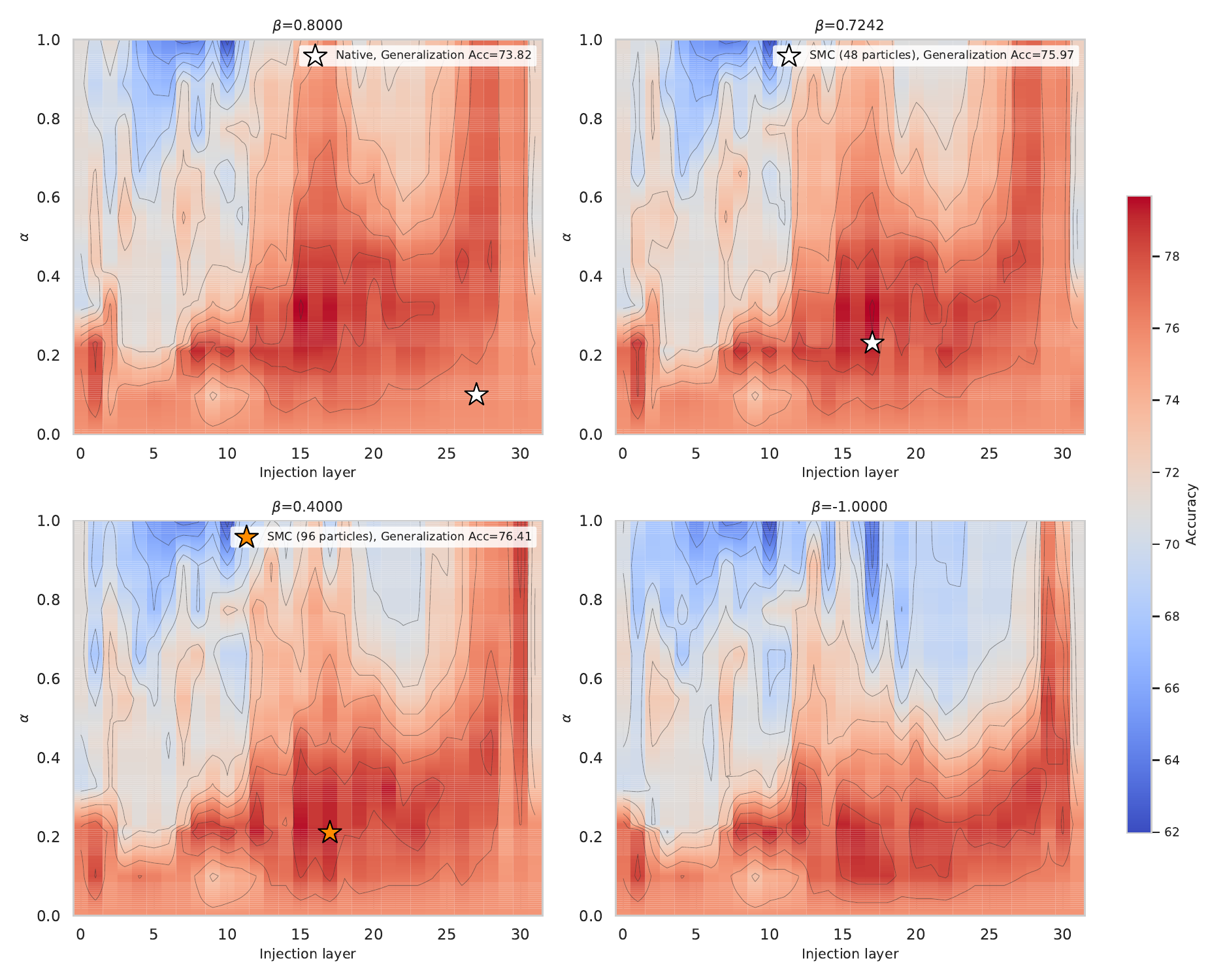}\vspace{-0.2cm}
    \caption{%
        Layer $\times$ $\alpha$ slice (faceted by $\beta$) of the full three-dimensional (layer, $\alpha$, $\beta$) grid search landscape for Spherical Steering on R-Bench/LLaVA, with Native and ActivationSMC's selected configurations marked. Native settles in a lower-reward region of the landscape, while SMC converges into a higher-reward mode, which corresponds to better held-out generalization accuracy for both particle counts.
    }
    \label{fig:heatmap-layer-alpha}
\end{figure}

To visualize this irregular landscape in terms of accuracy, and where each method lands within it, Figure~\ref{fig:heatmap-layer-alpha} shows 2D slices of the full (layer, \(\alpha\), \(\beta\)) grid search on R-Bench/LLaVA, with the Native and ActivationSMC solutions marked directly on the accuracy surface. These slices reveal a highly irregular landscape with several locally favorable regions (also visualized against the final particle distribution in Figure~\ref{fig:hyperparameter-multimodality}). Native's fixed configuration lands in a comparatively low-accuracy region, whereas ActivationSMC converges to a distinct high-accuracy region.

{These distributions illustrate retained configuration diversity in the evaluated populations; they do not by themselves establish preservation of distinct high-reward modes after resampling. Quantitative diversity and ancestry diagnostics are reported in Appendix~\ref{app:rev_diversity_ess}.}

\section{Classical Convergence Guarantees}
\label{appendix:convergence-SMC}
Let $\pi_{m}^N=N^{-1}\sum_{i=1}^N\delta_{\theta_i^{(m)}}$ denote the
particle population after the $m$-th reweight--resample--MH cycle.
Suppose the reward is bounded, say $r\in[0,1]$, so that each potential
satisfies $1\le G_m\le e^{\tau_m-\tau_{m-1}}$. Classical SMC theory
\citep{delmoral2004feynman,delmoral2013mean} then gives, for every
$p\ge1$ and bounded test function $\varphi$,
\begin{equation}
\label{eq:lp-bound}
\sqrt N\,\mathbb E\!\left[\big|\pi_{m}^N(\varphi)-\pi_{m}(\varphi)\big|^p\right]^{1/p}
\le a_p\,\|\varphi\|_\infty\sum_{q=0}^{m}\kappa_{q,m}\,\beta_{q,m}.
\end{equation}
Here the constant $a_p$ depends only on $p$. $\beta_{q,m}$ is the
Dobrushin contraction coefficient of the normalized Feynman--Kac
semigroup that propagates the population from step $q$ to step $m$,
combining reweighting by $G$ with the MH moves, and $\kappa_{q,m}$
bounds the relative oscillation of the accumulated potentials. The
bound shows that SMC attains the Monte Carlo rate $O(N^{-1/2})$, and
that well-mixing MH kernels make $\beta_{q,m}$ small, so early errors
are forgotten. If the MH proposals draw from $\nu_0$ with a fixed $p_g$
probability,
$\beta_{q,m}$ decays geometrically in $m-q$, and the right-hand side of
Eq.~\eqref{eq:lp-bound} is bounded uniformly in $m$ by a constant
depending on $p$, $p_g$, and $\tau_M$ \citep[Ch.~7]{delmoral2004feynman}.

Under the same conditions, the particle estimates satisfy a central
limit theorem, $\sqrt N\big(\pi_{m}^N(\varphi)-\pi_{m}(\varphi)\big)
\Rightarrow\mathcal N\big(0,\sigma_m^2(\varphi)\big)$
\citep{chopin2004central,delmoral2004feynman}, and their bias is of smaller order,
$\big|\mathbb E[\pi_{m}^N(\varphi)]-\pi_{m}(\varphi)\big|
\le c_m\|\varphi\|_\infty/N$
\citep{delmoral2004feynman,delmoral2009tree},
so the marginal law of each particle converges to $\pi_{m}$ at rate
$1/N$. \citet{beskos2016adaptive} establish consistency and the central
limit theorem when the tempering increments are chosen adaptively by an
ESS rule such as Eq.~\eqref{eq:ess}. These results are proved for
multinomial resampling \citep{delmoral2004feynman,chopin2004central,douc2008limit};
see \citet{douc2005comparison} for a comparison of resampling schemes.
The systematic resampling used in practice lacks a general central
limit theorem \citep{gerber2019negative}.

\end{document}